\documentclass{article}
\usepackage{arxiv}
\usepackage[utf8]{inputenc}
\usepackage[T1]{fontenc}
\usepackage[authoryear]{natbib}
\usepackage{amsmath,amssymb,bm}
\usepackage{graphicx,booktabs,array,multirow,tablefootnote}
\usepackage{tikz,subcaption,microtype}
\usepackage[toc,page]{appendix}
\usepackage{hyperref}
\usepackage{cleveref}
\usetikzlibrary{shapes.geometric, arrows.meta, positioning, calc, fit, backgrounds}

\newcommand{\HSIC}{\mathrm{HSIC}}
\newcommand{\CKA}{\widehat{\mathrm{CKA}}}
\newcommand{\LN}{\mathrm{LN}}
\newcommand{\bX}{\mathbf{X}}
\newcommand{\bY}{\mathbf{Y}}
\newcommand{\bK}{\mathbf{K}}
\newcommand{\bL}{\mathbf{L}}
\newcommand{\bone}{\mathbf{1}}

\newcommand{\tK}{\tilde{\mathbf{K}}}
\newcommand{\tL}{\tilde{\mathbf{L}}}
\newcommand{\bGX}{\mathbf{G}_X}       
\newcommand{\bGY}{\mathbf{G}_Y}       

\newcommand{\bh}{\mathbf{h}}
\newcommand{\bu}{\mathbf{u}}
\newcommand{\by}{\mathbf{y}}
\newcommand{\bv}{\mathbf{v}}

\newcommand{\bW}{\mathbf{W}}          
\newcommand{\bDeg}{\mathbf{D}_W}      
\newcommand{\Lap}{\mathbf{L}_G}       

\title{Spatial Operators Converge, Temporal Operators Diverge: A Factorial Study of Representational Identity in Traffic Forecasting}
\renewcommand{\shorttitle}{Spatial Operators Converge, Temporal Operators Diverge}
\date{}
\newcommand{\orcidauthor}[2]{\href{https://orcid.org/#1}{\includegraphics[height=1em]{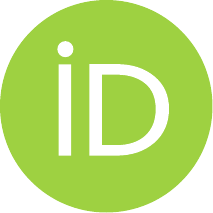}\hspace{1mm}#2}}
\author{%
  \orcidauthor{0009-0008-1691-0670}{Soban Nasir Lone}\thanks{Corresponding author.}
  \quad \orcidauthor{0009-0003-5012-7683}{Hamza Begic}
  \quad \orcidauthor{0000-0003-0203-9542}{Constantinos Antoniou}\\
  Chair of Transportation Systems Engineering, Technical University of Munich\\
  Munich, Germany\\
  \texttt{soban.lone@tum.de}\quad \texttt{hamza.begic@tum.de}\quad \texttt{c.antoniou@tum.de}}
\hypersetup{hidelinks,
  pdftitle={Spatial Operators Converge, Temporal Operators Diverge: A Factorial Study of Representational Identity in Traffic Forecasting},
  pdfauthor={Soban Nasir Lone, Hamza Begic, Constantinos Antoniou},
  pdfkeywords={Spatiotemporal models, Traffic forecasting, Explainable AI, Mechanistic interpretability}}
\begin{document}
\maketitle
\begingroup
\renewcommand{\thefootnote}{}
\footnotetext{GitHub Repository: \url{https://github.com/tum-tse/factorial-STGNN-interpret}}
\endgroup

\begin{abstract}
Spatiotemporal graph neural networks (STGNNs) for traffic forecasting have concentrated architectural effort on the spatial operator while treating the temporal module as interchangeable. We test whether that allocation is justified by what these models learn. A 2×2 factorial grid exchanges a spatial slot (GCN or GAT) and a temporal slot (BiLSTM or Transformer) against an otherwise identical template, with 13 positionally matched probes measuring representational change via centered kernel alignment calibrated against random-initialisation variance. Across five road networks in three countries and 100 trained models, the gap between the lowest and highest MAE averages about 1\% across datasets and forecast horizons, yet exchanging the temporal operator moves the learned representation by 3.4 to 8.0 times the initialisation noise floor, while exchanging the spatial operator barely clears it. Gradient measurements rule out the natural explanation: the spatial slot receives at least as much optimisation pressure as the temporal slot, so the two spatial operators converge rather than being neglected. Dirichlet energy increases with depth in every configuration, so oversmoothing does not account for the shallow designs that are conventional in this literature. Cross-dataset analysis shows that representational compatibility between networks depends on the temporal module: which dataset pairs are compatible changes with the choice of temporal module, and the structure that generalises across same-type networks is formed in the first block and lost in the second. The findings argue for reallocating STGNN design effort toward the temporal component and for computing any representational compatibility screen on the deployment architecture.
\end{abstract}

\section{Introduction}

Short-term traffic forecasting, predicting conditions such as speed or flow
a few minutes to an hour ahead, underpins signal control, ramp metering,
route guidance, and the early detection of congestion \citep{medina2022urban, ETAPredictionGraphderrow-pinion2021, walraven2016traffic}. Over the past
several years, spatiotemporal graph neural networks (STGNNs) have become the
standard approach to this
problem~\citep{yu2018spatio,li2018diffusion,wu2019graphwavenet}. These models
treat the road network as a graph in which each sensor is a node and edges
connect nearby or related sensors. They make predictions by combining a
spatial component that passes information between connected sensors with a
temporal component that captures how each sensor's readings change over time.

Comparatively little is known about how these models represent the traffic
patterns they predict. Most architectural progress has concentrated on the
spatial component, which has developed from spectral graph convolution
(GCN) through diffusion, graph attention (GAT), and adaptive or learned
adjacency \citep{li2018diffusion, zheng2020gman,
wu2019graphwavenet}. Graph convolution remains the most widely deployed
choice in this family, with graph attention as the standard alternative, where a
learned, input-dependent weighting of neighbours is wanted \citep{jiang2022graph}. The temporal component, by contrast, is usually chosen from a small conventional set of GRU, LSTM, temporal convolution, and, more recently
Transformer, and is rarely the subject of comparison
\citep{yu2018spatio, 10.1145/3583780.3615160}.
Whether this allocation of design effort is empirically justified has not
been tested directly. The question is difficult to answer from forecasting
error alone, because differences between competing models are frequently
within the variation induced by random initialisation, and are confounded by
parameter budget and training protocol. A related question is equally open: when two STGNNs differ in downstream behaviour, is this because they have
learned different internal representations, or because they decode similar
representations in different ways?

A second problem lies in the datasets used to test STGNN generalisation. The benchmark set most widely used in this literature contains two US highway
networks and two Chinese urban networks, so the data varies both by region and
road type at once. When a model transfers well between one dataset pair and
poorly between others, the difference cannot be cleanly attributed to
network topology, to sampling protocol, or to geographic region  \citep{lone2026tlsurvey}. Any claim
that a model has learned something about highway traffic, or about traffic in a particular region, remains confounded until the two factors can be
varied independently.

This paper addresses both problems with a controlled experimental design. On
the model side, we build a $2 \times 2$ factorial grid of forecasters as
explicit combinations of a spatial slot (GCN or GAT) and a temporal slot
(BiLSTM or Transformer). All four cells share an identical macro-template:
the same input projection, block depth, hidden width, residual wiring,
normalisation schedule, and output head. The template is deliberately
minimal rather than state-of-the-art. Adaptive adjacency, gated multi-scale
convolution, and skip-connection machinery are withheld, because adding them
unevenly across cells would confound the attribution the design is built to
support (\cref{sec:factorial}). The four levels are the operators the field actually deploys, rather than an
exhaustive sweep of operator space. GCN and GAT are the message-passing and
attention-based spatial operators most widely used in STGNN traffic
forecasting, and they differ in whether neighbour weights are fixed by the
adjacency or learned from the input. BiLSTM and Transformer are the
corresponding recurrent and attentional temporal modules, and they differ in
whether the temporal receptive field is built up sequentially or is global
from the first layer. Each factor, therefore, contrasts two distinct inductive
biases within a slot, while the levels remain the ones a practitioner would
realistically choose between. Every model is instrumented with 13 probe
positions defined by their location in the template rather than by the slot
content that fills them, which is what makes internal representations
comparable across the four cells.

On the data side, we add a European highway
dataset~\citep{begic2026bavaria} to the standard benchmark set. This gives
two highway networks in the United States, two urban networks in China, and
one highway network in Germany, a design in which road type and geographic
region can be disentangled. Each of the four cells is trained with five random
initialisations on each of the five datasets, giving 100 training runs in
total. Representational analysis is performed on the trained checkpoints
using centered kernel alignment (CKA), calibrated against an empirical noise
floor measured across initialisations. This is complemented by measurements
of Dirichlet energy on the graph, of gradient magnitude at each slot during
training, and of computational cost per cell.

This is an interpretability study rather than a modelling one. We propose no
new forecasting architecture and make no claim to improved accuracy; the
contribution is a measurement of what these models learn, together with the
protocol that makes such measurements interpretable. Five findings follow.

\begin{itemize}
\item \textbf{The temporal slot determines representational identity.}
Swapping the temporal operator moves the learned representation from 3.4 to 8.0
times the variation induced by random initialisation, while swapping the spatial operator moves it barely beyond that variation. The asymmetry is
localised at the probe immediately downstream of the temporal slot and
propagates forward, which is what distinguishes an architectural effect from
accumulated drift. Establishing this required a noise-floor-calibrated CKA
protocol, in which variation across random initialisations sets the
threshold for what counts as a meaningful architectural effect; the protocol
is reusable beyond traffic forecasting.

\item \textbf{The spatial null is a convergence result, not a neglect
result.} Measured gradients refute the natural explanation that the temporal
module dominates optimisation. The spatial slot receives as much activation
gradient as the temporal slot under recurrent modules, and more under
attentional ones, so the two spatial operators converge on
indistinguishable representations despite being trained hard.

\item \textbf{Oversmoothing does not account for shallow STGNN designs.}
Dirichlet energy rises rather than collapses from the first block to the
second in every cell on every network, and is roughly twice as high under
attentional temporal modules. At the depths conventional in this literature, node-level heterogeneity is preserved rather than lost.

\item \textbf{Cross-dataset compatibility is architecture-dependent.} Which
dataset pairs a trained model is representationally compatible with changes
with the temporal module, so compatibility is a property of the
architecture-dataset combination rather than of the datasets alone. This result rests on an empirical characterisation of the shared-initialisation
regime for feature-space CKA, which we report because it governs how such measurements should be made and compared across studies.

\item \textbf{Transferable structure is formed in the first block.} The
representational structure shared across networks of the same road type is
preserved or constructed through the first block under attentional temporal
modules and lost in the second, which localises where the reusable structure
sits in these architectures.
\end{itemize}

Two further elements support these findings. The factorial holds the parameter
budget, depth, width, and training protocol constant across cells, so that
observed representational differences can be attributed to the swapped
component. And a per-cell cost accounting in parameters, arithmetic, and inference latency places the representational findings on a footing that
bears on deployment decisions.

The remainder of the paper is organised as follows.
\Cref{sec:background} reviews prior work on STGNN architectures,
representational similarity analysis, oversmoothing, and STGNN transfer.
\Cref{sec:method} details the factorial design,
the shared template, the probe instrumentation, the CKA estimators and their
regimes of validity, the noise-floor calibration, and the cost-accounting
protocol. \Cref{sec:data} describes the five datasets and the graph and feature
conventions used for each. \Cref{sec:results} reports the findings above.
\Cref{sec:discussion} discusses their implications for STGNN architecture
practice and for cross-network reuse and
\Cref{sec:conclusion} concludes.

\section{Background and related work}
\label{sec:background}

\subsection{Spatiotemporal graph neural networks for traffic forecasting}
Spatiotemporal graph neural networks have become the standard modelling
paradigm for short-term traffic forecasting over the past several years,
displacing the classical statistical and convolutional approaches that
preceded them~\citep{medina2022urban,ETAPredictionGraphderrow-pinion2021,walraven2016traffic}.
The appeal of the paradigm is structural: a sensor network is naturally a
graph, and STGNNs factorise the forecasting problem into a spatial
component that propagates information between related sensors and a
temporal component that models how each sensor's own readings evolve, an
architectural split that has proven durable, even as the specific operators
filling each role have changed considerably~\citep{yu2018spatio,li2018diffusion,wu2019graphwavenet}.

Graph convolution has been the dominant spatial mechanism since the
earliest spatiotemporal formulations, with \citet{yu2018spatio}
introducing spectral graph convolution into the spatiotemporal setting
and \citet{li2018diffusion} reformulating spatial propagation as a
diffusion process on directed graphs. The template these works established
has since been elaborated with adaptive and self-learned
adjacency~\citep{wu2019graphwavenet}, dual and multi-branch adaptive graph
structures~\citep{liu2024stdagcn}, mixed-hop and multi-scale
propagation~\citep{10.14778/3551793.3551827}, and attention-weighted
graph structure~\citep{zheng2020gman}. GCNs remain, across this entire lineage, the most widely deployed spatial operator in production and benchmark STGNN
pipelines~\citep{jiang2022graph,luo2023stg4traffic,jin2023spatio}. GATs are the standard point of comparison whenever a
learned, input-conditioned neighbour weighting is preferred over one
fixed by the adjacency matrix, and have likewise been adopted widely
across weather-aware and multi-modal traffic
settings~\citep{brody2022attentive,muhammed2024}. Recent survey
and benchmark studies of the field consistently identify these two
mechanisms, graph convolutional and graph attentional aggregation, as the
spatial operators practitioners reach for first, with more elaborate
spatial designs typically presented as incremental refinements of one or
the other rather than as a distinct third
alternative~\citep{jiang2022graph,luo2023stg4traffic,li2023graph,jin2023spatio}.

The temporal side has followed a narrower trajectory. Early STGNNs paired
graph convolution with gated temporal convolution or GRUs for
computational efficiency~\citep{yu2018spatio,wu2019graphwavenet}, but
recurrent architectures, and long short-term memory networks and their
bidirectional variant in particular, have remained a durable default
whenever the modelling goal is long-range temporal dependency with proven
training stability~\citep{hochreiter1997long}. BiLSTMs are especially common in traffic applications, where access to
both past and future context within an input window have repeatedly been
shown to improve short-horizon accuracy over unidirectional recurrence,
and BiLSTM temporal encoders continue to be paired with a variety of
spatial and exogenous-feature front-ends in recent
work~\citep{wang2025bogracnnbilstm,muhammed2024}. Transformer-based temporal encoders have been adopted rapidly across the
field following their success in sequence modelling~\citep{vaswani2017attention}, with attention-based temporal
modules reported to better capture the long-range and multi-periodic
dependencies characteristic of traffic data than either convolutional or
recurrent alternatives~\citep{10.1145/3583780.3615160,zheng2020gman}.

The combination of a graph-convolutional or graph-attentional spatial
encoder with a recurrent or Transformer-based temporal encoder now
accounts for the large majority of STGNN architectures proposed in the
traffic forecasting literature, whether as the core forecasting model
itself~\citep{3495724.3497218,10.1145/3394486.3403118} or as the backbone
subsequently extended for continuous-depth or deeper spatiotemporal
variants~\citep{10.1145/3447548.3467430,s23156950} and for transfer and
pre-training pipelines~\citep{FlashSTSimpleUniversalli2024b,ren2024tpllm,FrequencyEnhancedPretrainingliu2024}.
Taken together, GCN and GAT on the spatial side, and BiLSTM and
Transformer on the temporal side, constitute the two pairs of operators
that recur most consistently across this literature, spanning both the
earlier recurrent-convolutional generation of models and the more recent
attention-centric one.

\subsection{Representational similarity analysis}
\label{sec:background-cka}
 
Representational similarity analysis characterises whole layers or
modules by the geometry of their activation spaces rather than by
individual features. Work in this vein has shown that vision
transformers develop similar representations in their middle
layers~\citep{raghu2021vision}, that transferred representations retain
structural similarity to their source~\citep{neyshabur2020being}, and that catastrophic forgetting disproportionately affects later
layers~\citep{ramasesh2021anatomy}. Centered Kernel Alignment has
become the standard instrument for such comparisons.
 
CKA addresses the shortcomings of earlier
measures such as canonical correlation analysis, in particular
instability when the sample count is small relative to the
representation dimension ~\citep{kornblith2019similarity}. It is invariant to orthogonal transformation
and isotropic scaling, which is what permits comparison across layers of
different widths and across independently trained models. With a linear
kernel, used throughout this paper, CKA is equivalent to a normalised
Hilbert--Schmidt Independence Criterion between the two representations'
Gram matrices.
 
The estimator must be matched to the comparison being made, and this
paper requires two. Comparisons within a dataset admit paired samples,
meaning that corresponding rows of the two representations are produced
by the same input, and can use the unbiased minibatch
estimator~\citep{song2012feature,nguyen2021wide}, whose batch-size independence matters when comparing checkpoints. Comparisons across
datasets have no such pairing. The unbiased ratio then collapses toward
zero irrespective of the underlying similarity, because it measures
statistical dependence between paired variables. A feature-space
formulation, comparing $d \times d$ feature-covariance matrices rather
than $n \times n$ Gram matrices, restores a well-posed question at the
cost of sensitivity to the feature-basis rotation that a random
initialisation fixes. \Cref{sec:cka} sets out both regimes and the
consequences of the second.

Two limitations bear directly on the claims made here. High CKA is
necessary but not sufficient for functional equivalence, since distinct
computations can produce geometrically similar activations through
low-pass filtering or over-regularisation~\citep{nguyen2021wide}. And the
pooling required to compare multi-dimensional activations discards
structure, in our case, the node dimension, which is the difference between
operators could, in principle, occupy without becoming visible to the
measurement. Beyond these, systematic reliability
studies~\citep{ding2021grounding,davari2023reliability} document that CKA
rankings between architectures depend on sample size, subsampling
protocol and estimator variant, and that CKA and alternative similarity measures can disagree about the same representations.
 
These findings motivate calibration rather than abandonment. Rather than judging a CKA value against an intuitive threshold, this paper measures the dissimilarity between two instances of the same architecture
produce when they differ only in random initialisation, and reports every
architectural comparison relative to that floor
(\cref{sec:contrasts}). Cross-dataset comparisons are additionally
restricted to model pairs sharing an initialisation, to control for
basis rotation. The effect is to restrict inference to
comparative claims, about differences between architectures and
orderings between dataset pairs, and to withhold it from absolute
magnitudes.

\subsection{Oversmoothing and graph-signal geometry}
\label{sec:background-oversmoothing}
 
Oversmoothing, the tendency of node representations to converge with
depth until distinct nodes become nearly indistinguishable, is among the
best-studied failure modes of graph neural networks. It was first
characterised for convolutional architectures by~\citet{li2018deeper},
who showed that repeated Laplacian smoothing drives node features toward
a subspace determined by the graph's connected components, and
formalised in the deep limit by~\citet{oono2020graph}, who showed that
node representations converge exponentially with depth to a
low-dimensional subspace independent of the input. The analysis has since
been extended to attention-based architectures~\citep{wu2023demystifying}
and to the interaction with oversquashing at long
range~\citep{topping2021understanding}; see \citet{rusch2023survey} for a
survey.
 
Two measures are conventional. Dirichlet energy on the graph Laplacian penalises differences
between adjacent nodes and derives from the graph signal
processing~\citep{ortega2018graph}; it decreases toward zero as oversmoothing sets in. The mean average distance
of~\citet{chen2020measuring} instead averages pairwise distance across
the whole graph, capturing oversmoothing as a collapse of
representational diversity independent of graph structure. The two are
complementary, since one weights pairs by adjacency and the other
weights all pairs equally, and disagreement between them localises
whether observed smoothing is between neighbours or global. We report
Dirichlet energy and a neighbourhood-restricted variant of the second
measure at the post-spatial-residual probe of each block
(\cref{sec:oversmoothing-metrics}).
 
The relevance of this literature to STGNNs is indirect but consequential.
Two blocks of spatiotemporal processing are the conventional depth in this
family~\citep{yu2018spatio,li2018diffusion,wu2019graphwavenet}, in explicit contrast to the deep stacks used in vision and language. The canonical
architecture papers motivate their designs on other grounds, principally
computational efficiency and the growth of the temporal receptive field, and
do not themselves invoke oversmoothing as a depth constraint. The
constraint is stated instead in survey treatments of the family, which
report that graph convolutional depth is typically limited to two layers
because stacking further layers oversmooths the node signal \citep{luo2023stg4traffic}, and it is the explicit
motivation for the line of work, proposing deeper or continuous-depth
spatiotemporal variants
\citep{10.1145/3447548.3467430, s23156950} . Such
designs reach for residual connections, normalisation, feature injection or edge dropping~\citep{xu2018jumping,chen2020simple,rong2020dropedge,zhao2020pairnorm}.
Whether the constraint binds at conventional STGNN depths is rarely tested:
shallow depth is adopted as a precaution more often than is concluded from
measurement, and direct measurement of oversmoothing within traffic
forecasting models is rare \citep{10.1007/978-3-031-43430-3_11}.
\Cref{sec:convergence} supplies that measurement for all four cells of the
factorial across all five datasets.

\subsection{Transfer learning for spatiotemporal traffic forecasting}
\label{sec:background-transfer}
 
Transfer learning between STGNN forecasters, the reuse of
representations or parameters learned on data-rich source networks to
accelerate learning on data-scarce targets, has grown into a substantial
subfield, with around 50 methods documented in a recent
survey~\citep{lone2026tlsurvey} across domain-adaptation, meta-learning,
federated, pre-train/fine-tune and inductive-transfer
approaches~\citep{tang2022dastnet,TransferLearningGraphmallick2020b,YOU2026132955}.
 
Two threads within it intersect with the analysis reported here, and we note them to make the intersection visible rather than to claim a
transfer contribution. First, source selection, deciding which of several available source datasets to pre-train on, is typically settled
by dataset availability or empirical trial, rather than being treated as a
measurement question. Whether two networks are representationally compatible as a source--target pair is an empirical property that could, in principle, be established before the target model is trained, and CKA is a natural candidate for establishing it. Second, fine-tuning conventions vary widely: some methods re-train the whole network, others freeze early layers and update only the temporal module or a task-specific head, others insert lightweight adapter layers or use parameter-efficient methods such as LoRA, and others apply prompt tuning to steer a frozen backbone \citep{FlashSTSimpleUniversalli2024b, ren2024tpllm, FrequencyEnhancedPretrainingliu2024}. The choice is usually made empirically rather than derived from evidence about where a transferable structure sits in the network.
 
The cross-dataset and layer-level analyses of
\cref{sec:cross-dataset,sec:transferable-structure} bear on both threads
without resolving either. We run no transfer experiments, propose no
source-selection procedure and evaluate the no freeze/fine-tune protocol.
What the measurements show is that cross-dataset compatibility rankings
depend on the temporal module, which suggests that a CKA-based source
screen should be computed on the architecture to be deployed, rather than
treated as a property of the dataset pair, and that under attentional
temporal modules, the structure generalising across networks of the same
road type is formed in the first block, which suggests a natural
boundary for freeze/fine-tune protocols in that regime. Validating either as a design principle is left to follow-up work.

\section{Methodology}
\label{sec:method}

\subsection{Factorial experimental design}
\label{sec:factorial}

\begin{figure}[t]
    \centering
    \includegraphics{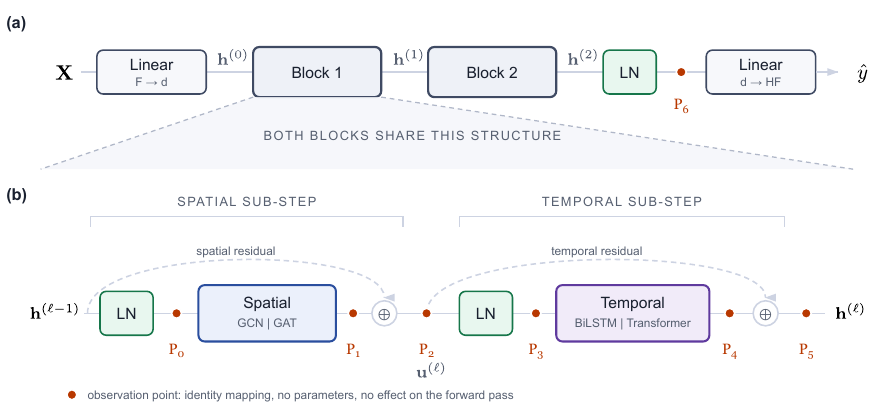}
    \caption{\textbf{Model template and block structure}. (a) The forecasting template: an input projection to hidden width $d$, $L=2$ spatiotemporal blocks, and a linear head decoding from the final timestep. (b) The internal structure of one block. Each sub-step applies its operator to a normalised input and adds the result back to the residual stream, shown as dashed arcs. The spatial and temporal slots are the only points of variation across the four cells of the factorial. Observation points $P_0$ to $P_5$ within each block, and $P_6$ after the final normalisation, are identity mappings that expose intermediate representations without altering the forward pass; \cref{tab:probes} defines each in terms of the quantities of \cref{sec:template}.}
    \label{fig:architecture}
\end{figure}

To study how spatial and temporal inductive biases shape learned
representations independently of architectural confounders, we instantiate a $2\times2$ factorial grid over two axes:
\begin{equation}
  \text{spatial}  \in \{\text{GCN},\;\text{GAT}\},
  \qquad
  \text{temporal} \in \{\text{BiLSTM},\;\text{Transformer}\}.
\end{equation}
This yields four model cells, which we label A (GCN with BiLSTM),
B (GCN with Transformer), C (GAT with BiLSTM) and D (GAT with
Transformer). All four share an identical macro-template: the same input
projection, number of blocks, hidden width, residual wiring,
normalisation, and output head. They are also trained with identical
hyperparameters (\cref{app:training}). The only difference between cells
is which operator fills each slot.

The labelling is chosen so that each comparison isolates one factor.
A and B share a spatial operator and differ only in the temporal one, as
do C and D, so comparing them isolates the temporal choice. A and C
share a temporal operator and differ only in the spatial one, as do B
and D, so comparing them isolates the spatial choice. Parameter counts
differ slightly between cells, since the operators themselves differ in
size (\cref{tab:cost}), but every other source of variation is held
fixed.

We deliberately keep this template minimal. Frontier STGNNs reach their
benchmark accuracy by adding further machinery to the same basic
structure, such as adaptive adjacency, gated multi-scale temporal
convolution, and cross-block skip connections. Any such elaboration could be added to a cell to raise its
accuracy, but adding it unevenly across cells, as reaching the frontier
accuracy on a per-cell basis would require, would confound the very attribution the factorial design exists to support: a representational difference between the two cells would then reflect the intended slot swap
entangled with whatever elaboration one model had inherited. We therefore
hold the macro-template fixed and pay a quantified accuracy cost for it,
reported in \cref{sec:accuracy}. Training hyperparameters are identical across all four cells and all five datasets and are listed in the Appendix (\cref{app:training}).

All four cells are trained with five fixed random initialisations (seeds) on each of five datasets, yielding
100 training runs in total.
Performance metrics are reported as means and standard deviations
across seeds; representational analysis uses per-seed checkpoints at
convergence.

\subsection{Shared architecture template}
\label{sec:template}

All four cells instantiate a single symmetric template that differs only in
the operators placed in its two slots. Let
$\bX \in \mathbb{R}^{B' \times T \times N \times F}$ denote a batch of $B'$
input windows, each covering $T$ timesteps over $N$ sensors with $F$
channels per sensor. The template first projects the input channels into a
hidden dimension $d$, then applies $L$ spatiotemporal blocks, and finally
decodes a forecast from the representation at the last timestep:
\begin{align}
  \bh^{(0)} &= \mathrm{Linear}_{F \to d}(\bX)
               \;\in\; \mathbb{R}^{B' \times N \times T \times d},
               \label{eq:in-proj}\\[2pt]
  \bh^{(\ell)} &= \mathcal{B}_\ell\!\left(\bh^{(\ell-1)}\right),
               \qquad \ell = 1, \ldots, L,
               \label{eq:stblocks}\\[2pt]
  \hat{\by} &= \mathrm{Linear}_{d \to HF}
               \!\left(\LN\!\left(\bh^{(L)}_{:,\,:,\,T,\,:}\right)\right)
               \;\in\; \mathbb{R}^{B' \times H \times N \times F}.
               \label{eq:head}
\end{align}
\Cref{fig:architecture}\,(a) shows this arrangement. Here $\mathcal{B}_\ell$ denotes the $\ell$-th spatiotemporal block defined below, $H$ is the forecast horizon in timesteps, and the subscript $T$ in~\eqref{eq:head} selects the representation at the final input timestep. The projection in~\eqref{eq:in-proj} also transposes the node and time axes,
so that subsequent operations can address either axis without further
reshaping. Unless stated otherwise we use $L = 2$ blocks, $d = 64$ hidden
dimensions, and $T = H = 12$ timesteps, corresponding to a one-hour input
window and a one-hour forecast horizon at five-minute resolution, or two
hours at ten-minute resolution.

Each block $\mathcal{B}_\ell$ applies a spatial and a temporal sub-step in sequence, spatial first, each wrapped in a pre-normalised residual connection, as shown in \cref{fig:architecture}\,(b). Writing $\mathcal{S}_\ell$ and $\mathcal{T}_\ell$ for the
spatial and temporal operators of block $\ell$, and $\bu^{(\ell)}$ for the
intermediate state between the two sub-steps:
\begin{align}
  \bu^{(\ell)} &= \bh^{(\ell-1)}
    + \mathcal{S}_\ell\!\left(\LN\!\left(\bh^{(\ell-1)}\right)\right),
    \label{eq:spatial-step}\\[2pt]
  \bh^{(\ell)} &= \bu^{(\ell)}
    + \mathcal{T}_\ell\!\left(\LN\!\left(\bu^{(\ell)}\right)\right).
    \label{eq:temporal-step}
\end{align}
Placing the normalisation before rather than after each operator routes gradient flow through the unnormalised residual stream, which stabilises
training without a learning-rate warmup schedule. A model with $L = 2$
blocks therefore contains five normalisation layers: two per block, plus a final normalisation before the output projection
in~\eqref{eq:head}.

The spatial operator $\mathcal{S}_\ell$ acts on the node axis. Its input is
reshaped to $\mathbb{R}^{B'T \times N \times d}$, so that every timestep of every window is treated as an independent graph instance over the same fixed adjacency. Two operators occupy this slot across the factorial. The
message-passing operator is a single graph convolution
layer~\citep{kipf2017semi} mapping $d \to d$, with self-loops added to the
adjacency, followed by an exponential linear unit and dropout. The
attentional operator is a single graph attention
layer~\citep{brody2022attentive} with $n_{h} = 4$ heads of width $d / n_{h}$
whose outputs are concatenated back to a width $d$, followed by the same
activation and dropout. Both use a dropout rate of $0.1$.

The temporal operator $\mathcal{T}_\ell$ acts on the time axis. Its input is
reshaped to $\mathbb{R}^{B'N \times T \times d}$, so that every sensor of
every window is treated as an independent sequence of length $T$. The
recurrent operator is a single-layer bidirectional
LSTM~\citep{hochreiter1997long} with hidden width $d/2$ per direction,
concatenated to $d$, returning the full hidden sequence rather than a
summary state so that the output retains the time axis. The
attentional operator is a single Transformer encoder
layer~\citep{vaswani2017attention} with $n_{h} = 4$ heads and feed-forward
width $128$, preceded by a fixed sinusoidal positional encoding. The
positional encoding is necessary because the reshaping above removes any
implicit ordering of the time axis from the operator's view. Both use a dropout rate of $0.1$.

Neither slot changes the shape of its input, which is what allows the four
cells to share the template, the probe positions of
\cref{sec:probes}, and the parameter budget accounting of
\cref{sec:cost}.

\subsection{Probe points}
\label{sec:probes}

Representational analysis requires access to intermediate activations at
positions that are meaningful and comparable across models. We instrument
the template with a fixed set of observation points, placed so that each one
corresponds to a named quantity in the block definition of
\cref{sec:template}. The instrumentation is passive: each observation point
is an identity mapping that returns its input unchanged, so the forward pass
of an instrumented model is numerically identical to that of an
uninstrumented one, and no probe contributes parameters or gradients.

Each block exposes six observation points, denoted $P_0$ through $P_5$, and a seventh point $P_6$ follows the final normalisation before the output projection. Their positions are marked in \cref{fig:architecture}, and \cref{tab:probes} defines each in terms of the quantities introduced in \cref{sec:template}. For an $L = 2$ model this yields
$2 \times 6 + 1 = 13$ observation points, traversed in the order.
\begin{equation}
  \underbrace{P_0^{(1)} \to P_1^{(1)} \to \cdots \to P_5^{(1)}}_{\text{block } 1}
  \;\to\;
  \underbrace{P_0^{(2)} \to P_1^{(2)} \to \cdots \to P_5^{(2)}}_{\text{block } 2}
  \;\to\; P_6 ,
  \label{eq:probe-sequence}
\end{equation}
where the superscript denotes the block index. Note that $P_6$ lies outside both blocks, in the model-level path of \cref{fig:architecture}\,(a), while $P_0$ through $P_5$ recur within each block as drawn in \cref{fig:architecture}\,(b). Where a specific position must be named, we abbreviate $P_i^{(\ell)}$ as b$\ell$.P$_i$, so that $P_4^{(1)}$ is written \texttt{b1.P4}; this is the form used in the figures.

\begin{table}[ht]
  \centering
  \caption{Observation points within block $\ell$, defined in terms of the
    quantities of \cref{sec:template}. The final point $P_6$ lies outside any
    block and observes the normalised representation entering the output
    projection.}
  \label{tab:probes}
  \begin{tabular}{@{}c l l@{}}
    \toprule
    Point & Quantity observed & Interpretation \\
    \midrule
    $P_0$ & $\LN(\bh^{(\ell-1)})$
          & Normalised input to spatial aggregation \\
    $P_1$ & $\mathcal{S}_\ell(\LN(\bh^{(\ell-1)}))$
          & Spatial operator output, before the residual sum \\
    $P_2$ & $\bu^{(\ell)}$
          & Block state after the spatial sub-step \\
    $P_3$ & $\LN(\bu^{(\ell)})$
          & Normalised input to temporal modelling \\
    $P_4$ & $\mathcal{T}_\ell(\LN(\bu^{(\ell)}))$
          & Temporal operator output, before the residual sum \\
    $P_5$ & $\bh^{(\ell)}$
          & Block output, entering the next block or the output head \\
    \addlinespace
    $P_6$ & $\LN(\bh^{(L)})$
          & Final normalised representation before decoding \\
    \bottomrule
  \end{tabular}
\end{table}

Observation points are identified by their position in the template rather
than by the operator that occupies the adjacent slot. The point labelled
$P_2$ in the second block denotes the state after that block's spatial
residual sum in every cell of the factorial, whether the spatial slot holds
the message-passing or the attentional operator. This positional identity is what makes the representations at a given point comparable across cells, and
it is the property that the factorial contrasts of \cref{sec:contrasts} rely on. Points $P_1$ and $P_4$ are of particular interest, since they isolate the
output of a slot before it is summed back into the residual stream and are
therefore the positions at which a change of operator is most directly
visible.

\subsection{Representational similarity estimators}
\label{sec:cka}

We use Centered Kernel Alignment \citep{kornblith2019similarity}
as the primary measure of representational similarity. CKA is invariant
to orthogonal transformation and isotropic scaling of representations,
which is what allows comparison across models trained from different
initialisations or on different datasets. Two comparison regimes arise in
this study and require different estimators. Comparisons within a dataset,
whether between probes of one model or between cells at a matched probe,
admit paired samples and use the unbiased minibatch estimator of
\cref{sec:cka-paired}. Comparisons across datasets have no sample pairing
available and use the feature-space estimator of \cref{sec:cka-cross},
which is built on the original biased estimator applied to feature
covariances rather than sample Gram matrices.

Activations at each probe are collected over 20 batches and pooled into a
matrix $\bX \in \mathbb{R}^{n \times d}$ by averaging over the node
dimension:
\begin{equation}
  \bX = \mathrm{reshape}
    \!\left(\frac{1}{N}\sum_{i=1}^{N}
    \mathrm{act}[\,\cdot,\,i,\,\cdot,\,\cdot\,]\right)
    \in \mathbb{R}^{(B' \cdot T) \times d}.
  \label{eq:pool}
\end{equation}
Averaging over nodes makes the pooled shape independent of graph size, so
that METR-LA at 207 nodes and Shenzhen at 627 nodes both yield
$\bX \in \mathbb{R}^{n \times 64}$ and can be compared directly. Up to
$n_{\mathrm{sub}} = 4{,}000$ rows are then drawn uniformly without
replacement. The subsampling generator is re-seeded to a fixed value
before every draw, so that the same rows are selected for every model and
observed differences reflect representation rather than sampling.

\subsubsection{Within-model and cross-cell CKA (paired samples)}
\label{sec:cka-paired}

When $\bX$ and $\bY$ are produced by the same sequence of input batches,
as in a layer-to-layer trajectory within one model or a cross-cell comparison on one dataset, we use the minibatch unbiased HSIC estimator of
\citet{nguyen2021wide}:
\begin{equation}
  \HSIC_\mathrm{U}(\bK,\bL)
  = \frac{1}{n(n-3)}
    \!\left[
      \mathrm{tr}(\tK\tL)
      + \frac{(\bone^\top\!\tK\bone)\,(\bone^\top\!\tL\bone)}{(n-1)(n-2)}
      - \frac{2\,\bone^\top\!\tK\tL\bone}{n-2}
    \right]\!,
  \label{eq:hsic-u}
\end{equation}
where $\bK = \bX_c\bX_c^\top$ and $\bL = \bY_c\bY_c^\top$ are formed from
the column-mean-centred representations $\bX_c$ and $\bY_c$, and $\tK$
denotes $\bK$ with its diagonal zeroed (likewise $\tL$).\

CKA follows as
\begin{equation}
  \CKA_\mathrm{U}(\bX,\bY)
  = \frac{\HSIC_\mathrm{U}(\bK,\bL)}
         {\sqrt{\HSIC_\mathrm{U}(\bK,\bK)\;\HSIC_\mathrm{U}(\bL,\bL)}}.
  \label{eq:cka-u}
\end{equation}
This estimator is batch-size independent, which matters when comparing
checkpoints whose batch boundaries may differ. Its pairing requirement,
that the $k$-th rows of $\bX$ and $\bY$ hold activations produced by the
same input, follows from $\HSIC_\mathrm{U}$ measuring statistical
dependence between paired variables.

The estimator in \eqref{eq:cka-u} is a ratio whose denominator approaches
zero when either representation is close to degenerate on a particular
subsample, and the resulting value can fall well outside $[-1,1]$. One
entry among the 194 cross-model matrices computed here showed such a
collapse, at \texttt{b2.P1}, with $\CKA_\mathrm{U} = -38.93$. Both
participating models had normal within-model CKA structure at that probe,
so the event was specific to the subsample rather than symptomatic of a
degenerate checkpoint. We excluded the affected entry by masking rather
than clamping it to the valid range, since clamping assigns it a
dissimilarity of $2.0$, outside the range the remaining entries occupy,
and biases the mean without any indication that it has done so. We
recommend screening for this condition by counting off-diagonal entries
below $-0.05$, rather than by testing only that the minimum exceeds $-1$,
which admits arbitrarily corrupted values.

\subsubsection{Cross-dataset CKA (independent samples)}
\label{sec:cka-cross}

When representations come from models trained on different sensor
networks, $\bX$ and $\bY$ are drawn from unrelated inputs and the pairing
assumption behind \eqref{eq:cka-u} fails. The two are statistically
independent, so $\mathbb{E}[\HSIC_\mathrm{U}] \approx 0$ irrespective of
how similar the two representation geometries are, and
$\CKA_\mathrm{U}$ returns spuriously near-zero values. We therefore
compare the $d \times d$ feature covariance matrices of the two activation
sets,
\begin{equation}
  \bGX = (\bX - \bar{\bX})^\top(\bX - \bar{\bX}),
  \qquad
  \bGY = (\bY - \bar{\bY})^\top(\bY - \bar{\bY}),
  \label{eq:gram-feat}
\end{equation}
\begin{equation}
  \CKA_\mathrm{feat}(\bX,\bY)
  = \CKA_\mathrm{biased}(\bGX,\,\bGY),
  \label{eq:cka-feat}
\end{equation}
where $\CKA_\mathrm{biased}$ is the original double-centred estimator
applied to these $d \times d$ matrices rather than to $n \times n$ Gram
matrices. The question this asks is whether two models organise their $d$
latent features into the same covariance structure, which is well posed
for independent samples and invariant to sample count. Subsampling from
$\bX$ and $\bY$ use separate draws, so that no spurious pairing is
introduced. Results are stored as a tensor
$\mathcal{C} \in \mathbb{R}^{5 \times 5 \times P}$ over the five datasets and
$P$ probe positions, with diagonal entries fixed to $1.0$.

The estimator in \eqref{eq:cka-feat} compares covariance matrices
expressed in each model's own coordinate system, and that coordinate
system is fixed by a random rotation at initialisation. Feature-space CKA
is therefore not invariant to that rotation. Two models trained on the
same dataset pair from independent initialisations converge to bases that
differ by a rotation of the $d$-dimensional feature space, and comparing
their covariances across unrelated coordinate systems returns values near
zero, whatever the underlying similarity. Two models trained from the same
initialisation converge to compatibly oriented bases and, on our datasets,
return values between $0.10$ and $0.47$. We control for this by
restricting cross-dataset feature-space CKA to model pairs sharing an
initialisation, giving five pairs per off-diagonal entry, and by reporting
uncertainty as the standard deviation across those five initialisations.
Comparative claims, meaning differences between cells and orderings
between dataset pairs, are invariant to the per-initialisation rotation
and survive this restriction. Absolute magnitudes are conditioned on it,
and we do not interpret them as a scale-free measure of dataset
compatibility. \Cref{sec:cross-dataset} verifies the resulting rank
ordering against a basis-invariant measure.

\subsection{Factorial contrasts and the noise floor}
\label{sec:contrasts}

For two cells $c_1, c_2$ trained on the same dataset from the same
initialisation, the paired-sample estimator of \cref{sec:cka-paired}
yields a probe-wise CKA vector $\bv(c_1,c_2) \in [0,1]^P$ with $P = 13$.
The mean dissimilarity over a probe subset
$\mathcal{P} \subseteq \{1,\ldots,P\}$ is
\begin{equation}
  \Delta(c_1, c_2, \mathcal{P}) = \frac{1}{|\mathcal{P}|}
    \sum_{p \in \mathcal{P}} \bigl(1 - \bv(c_1,c_2)_p\bigr).
  \label{eq:dissim}
\end{equation}

Four contrasts are defined by a choice of cell pairs and probe subset:

\begin{itemize}
  \item $S$, the spatial swap, over cell pairs
    $(\mathrm{A},\mathrm{C})$ and $(\mathrm{B},\mathrm{D})$ at
    $\mathcal{P}_S = \{\texttt{b1.P1}, \texttt{b1.P2}, \texttt{b2.P1},
    \texttt{b2.P2}\}$, the probes downstream of a spatial slot in each
    block.
  \item $T$, the temporal swap, over cell pairs
    $(\mathrm{A},\mathrm{B})$ and $(\mathrm{C},\mathrm{D})$ at
    $\mathcal{P}_T = \{\texttt{b1.P4}, \texttt{b1.P5}, \texttt{b2.P4},
    \texttt{b2.P5}\}$, the probes downstream of a temporal slot.
  \item $\mathrm{AD}$ and $\mathrm{BC}$, the two diagonal swaps, over
    $(\mathrm{A},\mathrm{D})$ and $(\mathrm{B},\mathrm{C})$ respectively
    at $\mathcal{P}_S \cup \mathcal{P}_T$. These compare cells differing
    in both slots.
\end{itemize}

The two diagonal contrasts are diagnostic rather than factorial. Under an
additive account in which each slot contributes independently to the
learned representation, swapping both slots should produce a larger effect
than swapping either alone, so $\mathrm{AD}$ and $\mathrm{BC}$ should
exceed $\max(\mathcal{S}, \mathcal{T})$. \Cref{sec:temporal-dominates} reports that they do
not. Probes $P_0$ and $P_3$ are excluded from every contrast. They observe the
normalised input to a slot rather than its output, so their values are
governed by the incoming residual stream rather than by the slot's own
transformation. Each contrast is averaged over the five initialisations
per dataset to give one mean dissimilarity per contrast per dataset, with
standard deviations across initialisations shown as error bars in
\cref{fig:contrasts}.

Some dissimilarity is present between any two independently trained
networks, including two instances of the same architecture, so a contrast
is interpretable only against an empirical baseline. We calibrate each
contrast against a floor computed at its own probe subset: the mean
dissimilarity between same-cell, different-initialisation model pairs at
$\mathcal{P}_S$ for $\mathcal{S}$, at $\mathcal{P}_T$ for $\mathcal{T}$, and at
$\mathcal{P}_S \cup \mathcal{P}_T$ for the both-slot contrasts, each
giving $4 \times \binom{5}{2} = 40$ pairs per dataset.

Matching the floor's probe subset to the contrast is necessary because cross-initialisation dissimilarity is not flat across the probe registry.
It is governed principally by depth: on METR-LA, the floor at
\texttt{b1.P1} is $0.006$ while at \texttt{b2.P1} it is $0.138$, and
\texttt{b2.P1} is among the noisiest positions in the registry on every
dataset, since it carries initialisation drift accumulated through the
whole of the first block. A floor pooled over a fixed subset outside a given contrast's own positions would therefore normalise $\mathcal{S}$ and $\mathcal{T}$ by
different amounts of accumulated drift, in a direction that varies by
dataset. Every contrast is reported both in absolute dissimilarity and as
a ratio to its own matched floor.

Both the contrast and its floor are small quantities estimated from a small number of model pairs, so the ratio between them is unstable, and its uncertainty cannot be obtained by propagating the numerator's standard deviation. We report 95\% confidence intervals on each ratio by
non-parametric bootstrap, resampling the pairs entering the numerator and
denominator independently with replacement over $B' = 10{,}000$ resamples
and taking the $2.5$th and $97.5$th percentiles of the resulting
distribution.

The cross-dataset comparisons of \cref{sec:cross-dataset} operate on the
five shared-initialisation CKA scalars per dataset pair defined in
\cref{sec:cka-cross}. To compare a dataset pair under a recurrent against
an attentional temporal module, we use a paired bootstrap over
$B' = 10{,}000$ resamples that draws initialisation indices jointly across
the two cells, preserving the pairing that controls for
per-initialisation basis rotation. Confidence intervals on differences
between distinct dataset pairs within one cell, use an unpaired bootstrap,
since those comparisons involve different pairs.


\subsection{Oversmoothing metrics}
\label{sec:oversmoothing-metrics}

Oversmoothing, the loss of node-level heterogeneity through repeated graph
convolution \citep{li2018deeper,oono2020graph}, is frequently invoked to
justify the shallow two-block design, conventional in STGNNs but is rarely
measured within them. We measure two proxies at the post-spatial residual
probe of each block, that is at $P_2$ of \cref{tab:probes}, over ten test
batches.

For each batch item $b$ and lookback timestep $t$, the spatial snapshot
$X_{b,t} \in \mathbb{R}^{N \times d}$ is extracted from the probe tensor
and its Dirichlet energy computed against the combinatorial graph
Laplacian $\Lap = \bDeg - \bW$, where $\bW \in \mathbb{R}^{N \times N}$ is the sensor-graph adjacency matrix and $\bDeg = \mathrm{diag}(\bW\bone)$ the corresponding degree matrix. Self-loops are excluded. 
$\Lap$ is formed once per dataset. Dirichlet energy per snapshot is:

\begin{equation}
  E(X_{b,t}) = \frac{\mathrm{tr}\!\left(X_{b,t}^\top \Lap\, X_{b,t}\right)}{Nd}.
  \label{eq:dirichlet}
\end{equation}
The reported value is the mean over all $(b,t)$ pairs. Computing energy
per snapshot rather than on a time-averaged activation preserves temporal
variation in spatial smoothness, since a model alternating between smooth
and non-smooth timesteps have the same mean activation as one that is
uniformly moderately smooth while differing in its distribution of $E$.
Higher energy indicates greater variation between neighbouring nodes, and
$E \to 0$ as depth increases is the signature of oversmoothing.

As a scale-invariant cross-check we use a variant of the mean average
distance of \citet{chen2020measuring}, which measures each node's
proximity to its graph neighbours relative to the overall spread of
representations. Writing $\mathbf{z}_i \in \mathbb{R}^d$ for the
representation of node $i$ at the probe position (the $i$-th row of the
spatial snapshot $X_{b,t}$):
\begin{equation}
  R(X_{b,t}) = \left.
    \frac{1}{N}\sum_{i=1}^{N}
      \frac{1}{|\mathcal{N}(i)|}\sum_{j \in \mathcal{N}(i)}
      \|\mathbf{z}_i - \mathbf{z}_j\|_2
  \middle/
    \frac{1}{N}\sum_{i=1}^{N}
      \|\mathbf{z}_i - \bar{\mathbf{z}}\|_2
  \right. ,
  \label{eq:ndr}
\end{equation}
with $\bar{\mathbf{z}} = N^{-1}\sum_k \mathbf{z}_k$. This differs from the original in
restricting the numerator to graph-adjacent pairs rather than all
$N(N-1)$ pairs, because oversmoothing is driven by repeated neighbourhood
aggregation and distant pairs, sharing no message-passing path, dilute the
signal. The Euclidean distance and centroid normalisation together make the ratio is invariant to representation magnitude, so that comparisons
across cells are not confounded by differing weight norms. Low $R$
indicates nodes close to their neighbours relative to the global spread,
the oversmoothing regime; high $R$ indicates strong neighbourhood
heterogeneity. $R$ is computed per snapshot and averaged alongside
Dirichlet energy, and the two agree in every directional conclusion
reported in \cref{sec:convergence}.

\subsection{Computational cost accounting}
\label{sec:cost}

To place the representational findings on a deployment footing, we report
parameter count, forward-pass arithmetic, and wall-clock inference latency
for each cell on each dataset. The measurement protocol and the full cost
table are given in \cref{app:cost} of the appendix. In the main text, cost enters only as
a practical observation in \cref{sec:convergence}: the attentional spatial
operator is both more expensive and representationally equivalent to the
message-passing one.

\section{Data}
\label{sec:data}

\subsection{Why data characteristics matter for interpretability}

The representational measurements used in this paper quantify how a model
routes information between its spatial and temporal components. What they
reveal, however, is not solely a property of the model: it is a joint
property of the model and the data it was trained on. A spatial encoder confronted with a sparse, tree-like highway graph faces a fundamentally
different inference problem than the same encoder confronted with a dense,
cyclic urban grid. Urban networks admit many alternative routes between two points, so congestion can propagate along several paths simultaneously and
dissipate through rerouting; the graph exhibits high connectivity, short
average path length, and frequent cycles created by intersecting streets.
Highway networks, by contrast, are close to linear chains of sensors, with
limited alternative routing, longer inter-sensor distances, and dynamics
dominated by shockwave propagation along a single corridor. These structural
differences change what a spatial part can do: on a highway graph, most of the predictive signal at a given horizon may already be encoded in a node's
own history and its immediate upstream neighbours, so a comparatively shallow spatial operator may suffice; on an urban grid, multi-hop
propagation across intersections may be genuinely necessary, favouring
architectures with wider receptive fields or global attention.

The temporal side is equally sensitive to the data-generating process.
Highway traffic, dominated by longer-distance and more homogeneous flows,
tends to show strong, regular daily and weekly periodicity with
comparatively smooth transitions. Urban arterial traffic is shaped additionally by signal timing, pedestrian interactions, turning movements,
and short block lengths, producing higher-frequency, noisier fluctuations
superimposed on the daily cycle. A temporal encoder's effective receptive
field, and therefore the choice between a recurrent module that builds
context sequentially and an attentional one that has global access from the
first layer interacts directly with which of these regimes it is asked to
model.

Finally, the very definitions of a node and an edge differ across datasets: sensor identity, direction, on/off-ramp topology, adjacency weighting scheme, and even the physical quantity recorded (speed vs.\ flow) vary across sources. Any claim that a spatial or temporal component is more important in general, rather than more important for a particular kind of graph, must be checked against data that varies road type and geographic region independently. This is the gap the dataset selection below is designed to cover: two US highway datasets, two Chinese urban datasets, and a European highway dataset, allowing road type (highway vs.\ urban) and region (US, China, Europe) to be disentangled rather than confounded, as they are in the conventional four-dataset STGNN benchmark.

\subsection{Dataset overview}

We evaluate our model family on five datasets spanning three regions and two road types, summarised in ~\cref{tab:datasets}. Four are established spatio-temporal forecasting benchmarks (METR-LA, PEMS-Bay, Chengdu, Shenzhen); the fifth, the Bavarian Autobahn dataset~\citep{begic2026bavaria}, was assembled from German federal motorway sensor records and is described in more detail below.

\begin{table*}[t]
\centering
\caption{Comparison of the five datasets used in this study. Adjacency type indicates how edge weights are derived (see text for details on typed edges in the Bavaria dataset).}
\label{tab:datasets}
\resizebox{\textwidth}{!}{
\begin{tabular}{lccccccc}
\toprule
Dataset & Region & Road type & Nodes & Edges & Interval & Span & Adjacency type \\
\midrule
METR-LA & US (Los Angeles) & Highway & 207 & 1722 & 5 min & 4 months & Distance-based (Gaussian kernel) \\
PEMS-Bay & US (Bay Area) & Highway & 325 & 2694 & 5 min & 6 months & Distance-based (Gaussian kernel) \\
Chengdu & China (urban) & Urban & 524 & 1120 & 10 min & $\sim$4 months & Connectivity-based (binary) \\
Shenzhen & China (urban) & Urban & 627 & 4845 & 10 min & $\sim$4 months & Connectivity-based (binary) \\
Bavaria$^*$ & Europe (Germany) & Highway & 178 & 207 & 5 min & 14 months & Distance-based (Gaussian kernel) \\
\bottomrule
\end{tabular}
}
\end{table*}

The design is deliberately controlled: METR-LA and PEMS-Bay isolate the US highway use case; Chengdu and Shenzhen isolate the Chinese urban use case; and Bavaria adds a third, previously unexplored use case: a European highway. Comparing Bavaria against the two US highway datasets holds road type fixed while varying region; comparing Bavaria against the Chinese datasets holds neither fixed, but comparing Bavaria against METR-LA/PEMS-Bay and against Chengdu/Shenzhen jointly lets us attribute a similarity pattern to road type, to region, or to both, rather than being forced to guess, as is the case with the conventional four-dataset benchmark alone.

\paragraph{METR-LA and PEMS-Bay}

METR-LA and PEMS-Bay record loop-detector speed measurements on the Los Angeles County and Bay Area highway networks, respectively, and are the two most widely used spatio-temporal traffic benchmarks in the relevant literature~\citep{li2018diffusion}. Both networks are sparse and near-linear: sensors sit along a small number of interconnected freeways, adjacency is defined by a thresholded Gaussian kernel over road-network distance so that only physically nearby sensors are connected, and the resulting graphs have low average degree relative to their node counts. Traffic on both networks is dominated by long-distance commuter flow with a strong, regular peak-hour structure.

For our purposes, these two datasets serve as the highway, US-region anchor of the design. Any representational pattern that recurs across both, for instance, a particular temporal choice producing markedly different representations regardless of which spatial operator is paired with it, can be attributed to the highway/US regime rather than to an idiosyncrasy of one city's sensor layout, since the two networks are geographically and administratively independent while sharing road type and region.

\paragraph{Chengdu and Shenzhen}

Chengdu and Shenzhen are urban road-network datasets drawn from Chinese city traffic-monitoring systems, with adjacency defined by binary road connectivity rather than distance-based kernels, reflecting denser, more irregular urban topologies with many short edges and frequent junctions. Both networks are substantially larger by node count than the US highway datasets (524 and 627 nodes, respectively) and operate at a coarser native sampling interval (10 minutes), consistent with the aggregation practices typically used for urban loop or camera-derived counts.

These two datasets serve as the urban, China-region anchor. Because they differ from METR-LA/PEMS-Bay in both road type and region simultaneously, comparisons against them alone cannot separate the two factors, a limitation of the standard four-dataset benchmark that motivates the addition of the Bavarian dataset below. Within our design, Chengdu and Shenzhen are primarily useful for checking whether spatial-versus-temporal attribution patterns generalise to denser, cyclic graphs and to a different traffic regime (signal-influenced, shorter-headway urban flow), and for assessing whether findings from one architecture and one dataset generalise across the wider model family and qualitatively different network structures.

\paragraph{Bavarian Autobahn dataset}
\label{sec:bavaria}

To disentangle road type from region, we make use of a highway dataset from the Southern Bavaria motorway network, introduced by \citet{begic2026bavaria} and sourced from the German Federal Motorway Company (Autobahn GmbH des Bundes).

The full Autobahn monitoring network covers 14 highway routes and roughly 951 sensor sites; \citet{begic2026bavaria} scopes the dataset to the A8--A99--A9 sub-network, the busiest motorway triangle in Southern Bavaria, connecting Munich's ring road to the Salzburg/Austria freight corridor (A8) and the Nuremberg--Berlin corridor (A9). After removing sensors below a minimum data-availability threshold, the graph contains 178 nodes and 207 directed, typed edges (mainline-to-mainline, entry-ramp-to-mainline, exit-ramp chains, and inter-corridor merge connections), spanning approximately 242\,km of motorway. Edge weights follow the same Gaussian-kernel-over-distance convention used for METR-LA and PEMS-Bay, making the two highway datasets structurally comparable in their adjacency construction while remaining geographically and administratively independent.

Raw records are 1-minute-aggregated cross-sectional measurements covering January 2025 -- February 2026 ($\sim$14 months). For model input, we resample to 5-minute granularity, matching the horizon conventions used across the other datasets.

The dataset carries a richer per-node feature vector than the other four,
comprising total vehicle flow, truck flow, passenger-car flow, total vehicle
speed and occupancy rate, together with a validated set of five
meteorological covariates derived by \citet{begic2026bavaria} from
co-located Autobahn weather stations. However, none of these additional channels is
used here. All five datasets are consumed as a single speed reading per
sensor, since cross-dataset representational comparison requires that the models being compared have seen inputs of the same form. The additional
Bavarian channels open a further interpretability question, namely, whether
and where a model routes exogenous hazard information through the spatial
rather than the temporal component, but answering it would require a
different experimental design, and we leave it to future work.

Paired against METR-LA and PEMS-Bay, the Bavarian dataset holds road type fixed (highway) while varying region (Europe vs.\ US), letting us test whether a spatial or temporal choice that appears dominant on US highways is a property of highway topology in general or specific to US infrastructure and driving behaviour. Paired against Chengdu and Shenzhen, it holds a region loosely varied while sharply changing road type. Because the same model family (spatial choice $\times$ temporal choice, changed one at a time) is trained on all five datasets, any divergence in which component the interpretability tools identify as dominant can, for the first time in this line of work, be traced to region, to road type, or to their interaction, rather than being an artefact of comparing datasets that differ on both axes simultaneously.

\begin{table*}[h]
\centering
\setlength{\tabcolsep}{5pt}
\renewcommand{\arraystretch}{1.15}
\caption{Forecasting accuracy (MAE\,/\,RMSE) at step horizons 3,\,6,\,12.
  Mean $\pm$ std across 5 random seeds.
  Temporal resolution per dataset: METR-LA, PeMS-Bay, Bavaria 5\,min; 
  Chengdu, Shenzhen 10\,min.
  \textbf{Bold} = best per (dataset,\,horizon,\,metric).}
\label{tab:accuracy}
\begin{tabular}{llrrrrrr}
\toprule
Dataset & Model & \multicolumn{2}{c}{Horizon\,3} & \multicolumn{2}{c}{Horizon\,6} & \multicolumn{2}{c}{Horizon\,12} \\
\cmidrule(lr){3-4} \cmidrule(lr){5-6} \cmidrule(lr){7-8}
 &  & MAE & RMSE & MAE & RMSE & MAE & RMSE \\
\midrule
 \multirow{4}{*}{METR-LA} 
   & GCN + BiLSTM & \textbf{2.966\scriptsize{±0.004}} & \textbf{5.777\scriptsize{±0.013}} & \textbf{3.530\scriptsize{±0.009}} & 7.104\scriptsize{±0.021} & 4.392\scriptsize{±0.018} & 8.883\scriptsize{±0.046} \\
   & GCN + Transformer & 2.968\scriptsize{±0.007} & 5.791\scriptsize{±0.025} & 3.544\scriptsize{±0.013} & 7.149\scriptsize{±0.040} & 4.437\scriptsize{±0.020} & 8.948\scriptsize{±0.062} \\
   & GAT + BiLSTM & 2.975\scriptsize{±0.007} & 5.799\scriptsize{±0.025} & 3.536\scriptsize{±0.008} & \textbf{7.098\scriptsize{±0.004}} & \textbf{4.384\scriptsize{±0.007}} & \textbf{8.848\scriptsize{±0.022}} \\
   & GAT + Transformer & 2.970\scriptsize{±0.003} & 5.787\scriptsize{±0.013} & 3.544\scriptsize{±0.005} & 7.142\scriptsize{±0.017} & 4.417\scriptsize{±0.007} & 8.904\scriptsize{±0.009} \\
\midrule
 \multirow{4}{*}{PeMS-Bay} 
   & GCN + BiLSTM & 1.412\scriptsize{±0.002} & \textbf{3.010\scriptsize{±0.007}} & \textbf{1.869\scriptsize{±0.006}} & \textbf{4.235\scriptsize{±0.032}} & \textbf{2.458\scriptsize{±0.018}} & \textbf{5.640\scriptsize{±0.044}} \\
   & GCN + Transformer & \textbf{1.410\scriptsize{±0.003}} & 3.015\scriptsize{±0.003} & 1.878\scriptsize{±0.003} & 4.274\scriptsize{±0.015} & 2.494\scriptsize{±0.008} & 5.700\scriptsize{±0.040} \\
   & GAT + BiLSTM & 1.415\scriptsize{±0.002} & 3.025\scriptsize{±0.006} & 1.885\scriptsize{±0.005} & 4.288\scriptsize{±0.011} & 2.498\scriptsize{±0.009} & 5.754\scriptsize{±0.026} \\
   & GAT + Transformer & 1.415\scriptsize{±0.004} & 3.031\scriptsize{±0.007} & 1.888\scriptsize{±0.005} & 4.316\scriptsize{±0.021} & 2.518\scriptsize{±0.012} & 5.785\scriptsize{±0.046} \\
\midrule
 \multirow{4}{*}{Chengdu} 
   & GCN + BiLSTM & 2.673\scriptsize{±0.003} & 3.949\scriptsize{±0.004} & 3.141\scriptsize{±0.004} & 4.632\scriptsize{±0.008} & 3.892\scriptsize{±0.010} & 5.636\scriptsize{±0.024} \\
   & GCN + Transformer & 2.687\scriptsize{±0.006} & 3.974\scriptsize{±0.012} & 3.167\scriptsize{±0.006} & 4.668\scriptsize{±0.013} & 3.940\scriptsize{±0.009} & 5.694\scriptsize{±0.017} \\
   & GAT + BiLSTM & \textbf{2.672\scriptsize{±0.002}} & \textbf{3.946\scriptsize{±0.005}} & \textbf{3.139\scriptsize{±0.001}} & \textbf{4.623\scriptsize{±0.008}} & \textbf{3.888\scriptsize{±0.005}} & \textbf{5.625\scriptsize{±0.016}} \\
   & GAT + Transformer & 2.684\scriptsize{±0.004} & 3.967\scriptsize{±0.010} & 3.163\scriptsize{±0.004} & 4.660\scriptsize{±0.014} & 3.931\scriptsize{±0.010} & 5.677\scriptsize{±0.020} \\
\midrule
 \multirow{4}{*}{Shenzhen} 
   & GCN + BiLSTM & \textbf{2.281\scriptsize{±0.008}} & \textbf{3.487\scriptsize{±0.014}} & \textbf{2.630\scriptsize{±0.015}} & 4.113\scriptsize{±0.024} & 3.100\scriptsize{±0.026} & 4.878\scriptsize{±0.037} \\
   & GCN + Transformer & 2.311\scriptsize{±0.006} & 3.528\scriptsize{±0.016} & 2.690\scriptsize{±0.011} & 4.194\scriptsize{±0.026} & 3.199\scriptsize{±0.022} & 5.009\scriptsize{±0.033} \\
   & GAT + BiLSTM & 2.283\scriptsize{±0.006} & 3.489\scriptsize{±0.011} & 2.631\scriptsize{±0.009} & \textbf{4.106\scriptsize{±0.023}} & \textbf{3.098\scriptsize{±0.016}} & \textbf{4.866\scriptsize{±0.031}} \\
   & GAT + Transformer & 2.306\scriptsize{±0.005} & 3.517\scriptsize{±0.013} & 2.680\scriptsize{±0.008} & 4.169\scriptsize{±0.027} & 3.180\scriptsize{±0.015} & 4.968\scriptsize{±0.030} \\
\midrule
 \multirow{4}{*}{Bavaria} 
   & GCN + BiLSTM & \textbf{5.065\scriptsize{±0.007}} & \textbf{8.764\scriptsize{±0.013}} & \textbf{5.697\scriptsize{±0.011}} & \textbf{9.927\scriptsize{±0.023}} & \textbf{6.727\scriptsize{±0.019}} & \textbf{11.632\scriptsize{±0.042}} \\
   & GCN + Transformer & 5.069\scriptsize{±0.003} & 8.770\scriptsize{±0.024} & 5.705\scriptsize{±0.003} & 9.946\scriptsize{±0.025} & 6.745\scriptsize{±0.006} & 11.668\scriptsize{±0.041} \\
   & GAT + BiLSTM & 5.066\scriptsize{±0.005} & 8.780\scriptsize{±0.022} & 5.702\scriptsize{±0.003} & 9.948\scriptsize{±0.027} & 6.740\scriptsize{±0.008} & 11.695\scriptsize{±0.053} \\
   & GAT + Transformer & 5.078\scriptsize{±0.010} & 8.796\scriptsize{±0.009} & 5.720\scriptsize{±0.010} & 9.989\scriptsize{±0.007} & 6.774\scriptsize{±0.015} & 11.746\scriptsize{±0.018} \\
\bottomrule
\end{tabular}
\end{table*}

\newcommand{\NEEDNUM}[1]{\textcolor{red}{\textbf{[#1]}}}

\section{Results}
\label{sec:results}

\subsection{The four configurations have similar forecasting accuracy}
\label{sec:accuracy}

\Cref{tab:accuracy} reports MAE and RMSE at horizons of 3, 6 and 12
timesteps for every cell on every dataset. Across the 15 dataset--horizon combinations, the gap between the lowest and highest MAE was $0.035 \pm 0.026$ (mean $\pm$ SD across combinations). Expressed as a percentage of the four configurations' mean MAE for each combination, the gap averaged 1.1\% and reached 3.2\% for Shenzhen at horizon 12 (an absolute gap of 0.101). No single configuration ranked first across all datasets.

This similarity in accuracy is partly a consequence of the minimal template
motivated in \cref{sec:factorial}. Frontier STGNNs reach higher accuracy
on these benchmarks by elaborating the same message-passing and
recurrence skeleton with learned or adaptive adjacency, gated multi-scale
temporal convolution, cross-block skip connections, and
embedding-augmented input pipelines
\citep{3495724.3497218, 10.1145/3394486.3403118,
10.14778/3551793.3551827, wu2019graphwavenet}. Any of these could be
added to any cell. Adding them differentially, as reaching frontier accuracy per cell would require, would entangle the intended slot swap
with whatever elaboration one model had inherited, and would defeat the
attribution the factorial exists to support. We pay a quantified accuracy
cost for a controlled comparison, and the remainder of this section shows
that these architectures differ internally far
more than their forecasts suggest.

\subsection{The temporal operator determines representational identity}
\label{sec:temporal-dominates}

\begin{figure}[t]
  \centering
   \includegraphics[width=\linewidth]{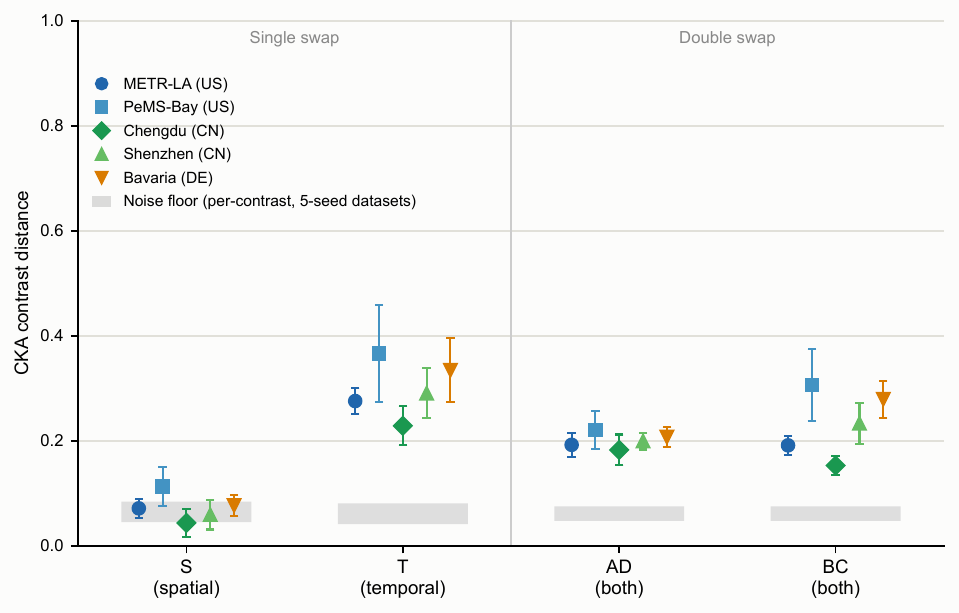}
  \caption{Representational effect of each architectural swap, in mean
    dissimilarity $1 - \mathrm{CKA}$, with each contrast's own matched
    noise floor shaded. The temporal swap ($T$) sits several times above
    its floor on every network; the spatial swap ($S$) sits at or just
    above its own. The two both-slot swaps ($AD$, $BC$) track
    $T$ rather than falling between $S$ and $T$, which is what an additive spatial contribution would produce. Per-dataset values and
    bootstrap intervals are given in \cref{tab:st-bootstrap}.}
  \label{fig:contrasts}
\end{figure}

\Cref{fig:contrasts} reports the four factorial contrasts
against the matched noise floors defined in \cref{sec:contrasts}.
Exchanging the temporal operator moves the representation between
3.40$\times$ and 8.03$\times$ its floor, and the
95\% bootstrap interval excludes unity by a wide margin on all five
networks. Exchanging the spatial operator moves it between
0.97$\times$ and 1.53$\times$ its floor, and the
interval excludes unity on three of the five (\cref{tab:st-bootstrap}).
The ordering is the load-bearing result, and it holds without exception: on every network, the temporal swap produces the larger effect by a factor of roughly 3 to 5.

The absolute reading of the spatial contrast requires more care than the
ordering does. Its mean sits above its floor rather than on it, but by a
margin that never exceeds about half the floor again, and that is not
resolvable at five initialisations on two of the five networks. We
therefore do not claim that the two spatial operators produce identical
representations. We claim that the difference they produce is of the same
order as the difference between two independently initialised instances
of the same architecture, a margin that no accuracy comparison at this scale
could detect.

Two further features of \cref{fig:contrasts} bear on the same
point. Both both-slot contrasts sit close to $T$ rather than between $S$
and $T$ on every dataset. Under an additive model with a non-trivial
spatial contribution, swapping both slots should exceed swapping the
temporal slot alone; it does not. And the ordering is stable across two
road types, three regions and two adjacency conventions, which is a
stronger invariance than the factorial alone was designed to test.

\begin{figure}[t]
  \centering
  \includegraphics[width=\linewidth]{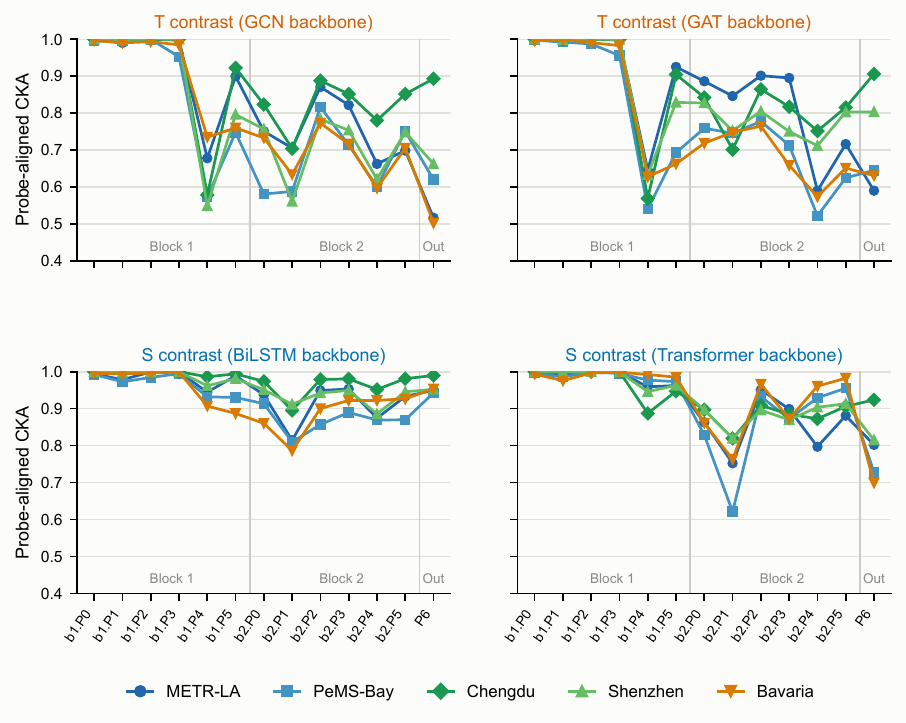}
  \caption{\textbf{Where each swap takes effect}. Probe-aligned CKA between cells
    differing in one slot, traced across all 13 probe positions, with the
    temporal contrast in the upper row and the spatial contrast in the
    lower row. The temporal contrast is flat through the spatial
    sub-step of Block~1 and falls sharply at \texttt{b1.P4}, the first
    probe downstream of the temporal slot, remaining depressed
    thereafter. The spatial contrast stays high throughout, with its only
    appreciable deflection at \texttt{b2.P1} under a Transformer
    backbone. The y-axis starts at 0.4 to improve visibility, since no value lies below it.}
  \label{fig:adjacent-profiles}
\end{figure}

\Cref{fig:adjacent-profiles} localises both effects and shows that the
temporal contrast is not an accumulation of small differences. It is flat
through the spatial sub-step of Block~1, drops abruptly at the first
probe downstream of the temporal slot, and stays depressed through the
output. The divergence appears exactly where the two architectures first
differ and propagates forward, which is the signature of a genuine
architectural effect rather than of drift between initialisations. The
spatial contrast, by contrast, never diverges anywhere: the two operators
do not separate and then reconverge; they simply track one another. It is one visible deflection, at the second block's spatial slot output under a
Transformer backbone, which is the first of three measurements that we return
to in \cref{sec:convergence}.

\subsection{The spatial slot is gradient-rich and representationally convergent}
\label{sec:convergence}

The natural explanation for the asymmetry in
\cref{sec:temporal-dominates} is that the temporal module dominates
optimisation, leaving the spatial slot too weak a learning signal to
differentiate its operators. We tested this directly by measuring the
ratio of gradient magnitude at the temporal slot to that at the spatial
slot during training. The hypothesis is not supported, and the direction
of the result is the opposite of what it predicts. Activation-gradient
ratio ($\|\Delta_{\mathcal{T}}\| / \|\Delta_{\mathcal{S}}\|$) never exceeds 1.52 and sits near unity in the recurrent cells; in the attentional cells, it falls to 0.41–0.78, meaning the spatial slot receives roughly twice the activation gradient the temporal slot does. Parameter-gradient ratios are below one in every cell measured. The spatial slot is not starved of a learning signal. It receives more of it than the temporal slot.

The spatial null is therefore a convergence result rather than a neglect
result. Both aggregation operators are under substantial optimisation
pressure, and both arrive at representations that cannot be distinguished
from initialisation noise at the resolution of this measurement. The
forecasting task, together with a fixed adjacency, appears to constrain
what the spatial sub-step should compute closely enough that the
mechanism used to compute it leaves no representational signature.

\begin{figure}[t]
  \centering
  \includegraphics[width=\linewidth]{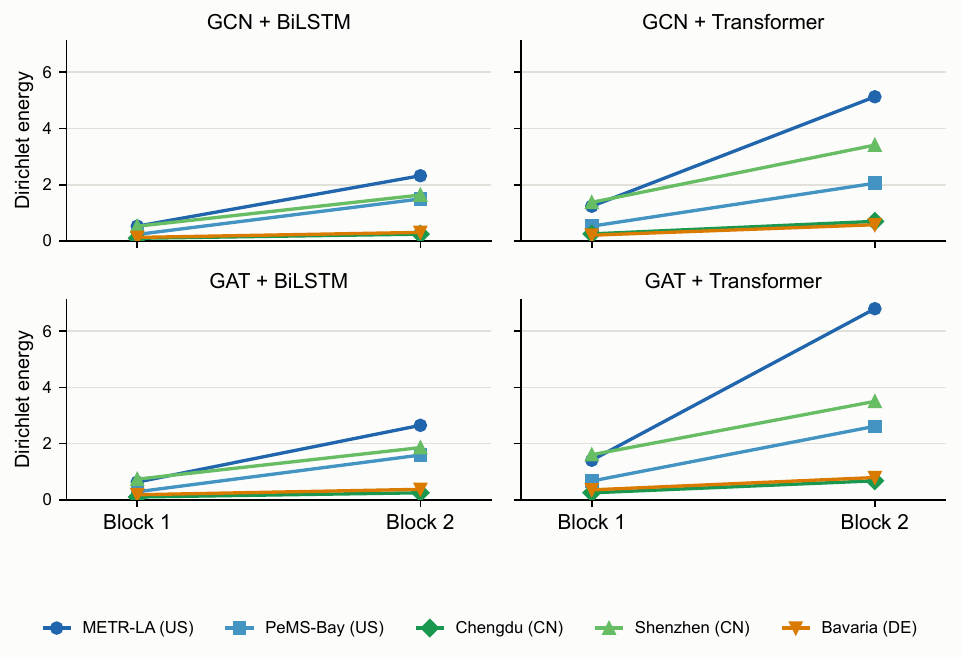}
  \caption{Dirichlet energy at the post-spatial-residual probe of each
    block, by cell and dataset. Energy rises from Block~1 to Block~2 in
    every cell on every network, so no configuration studied here
    oversmooths at this depth. Block-2 energy is consistently higher
    under attentional than under recurrent temporal modules. Note that
    the vertical scale differs between panels.}
  \label{fig:dirichlet-oversmoothing}
\end{figure}

\Cref{fig:dirichlet-oversmoothing} adds a second measurement and rules
out a widely invoked alternative. Dirichlet energy rises from Block~1 to
Block~2 in every cell on every network. No configuration studied here
oversmooths: the pre-normalised residual template preserves, and in fact
amplifies, node-level heterogeneity across the two blocks. This removes
oversmoothing as an explanation for the shallow depth conventional in
this literature, at least at $L = 2$. It does not establish that two
blocks is the right depth, only that two blocks is not
oversmoothing-limited; a depth sweep would be needed for the former. The
neighbourhood distance ratio of \cref{sec:oversmoothing-metrics} agrees
in every directional conclusion.

Three measurements now point the same way, and together they refine the
spatial null rather than merely restating it. Under attentional temporal modules, the spatial slot receives relatively more gradient (0.64 against 1.15 pooled across the four datasets with gradient
measurements), carries roughly $2.1\times$ the Block-2
Dirichlet energy, and shows the only appreciable spatial-contrast deflection anywhere in the network
(\cref{fig:adjacent-profiles}, \texttt{b2.P1}). The reading of this support is that the temporal operator governs how much node-level heterogeneity the spatial layers are optimised to preserve, and that the
spatial operator choice becomes consequential only once the temporal
module leaves room for it to be. We state this as a hypothesis. The three
measurements co-occur across four cells and are consistent with the
account, but no intervention has been run. An energy-matched training
protocol, or a spatial-operator sweep at a fixed temporal module and varied
width, would test it.

The representational convergence of the two spatial operators has a cost
dimension. The attentional spatial operator adds roughly 8,000 parameters
over the message-passing one through its two additional linear
projections, roughly 55\% more inference time on CPU, and returns nothing
representationally (\cref{tab:cost}). The temporal swap, by contrast,
adds roughly 17,000 parameters and roughly 26\% more inference time but
produces a representational change several times the noise floor.
Parameter counts and per-cell latencies are given in \cref{tab:cost};
the marginal-premium analysis is in \cref{app:cost-figure}.

\subsection{Cross-dataset compatibility depends on the temporal operator}
\label{sec:cross-dataset}

\begin{figure}[t]
  \centering
  \includegraphics[width=\linewidth]{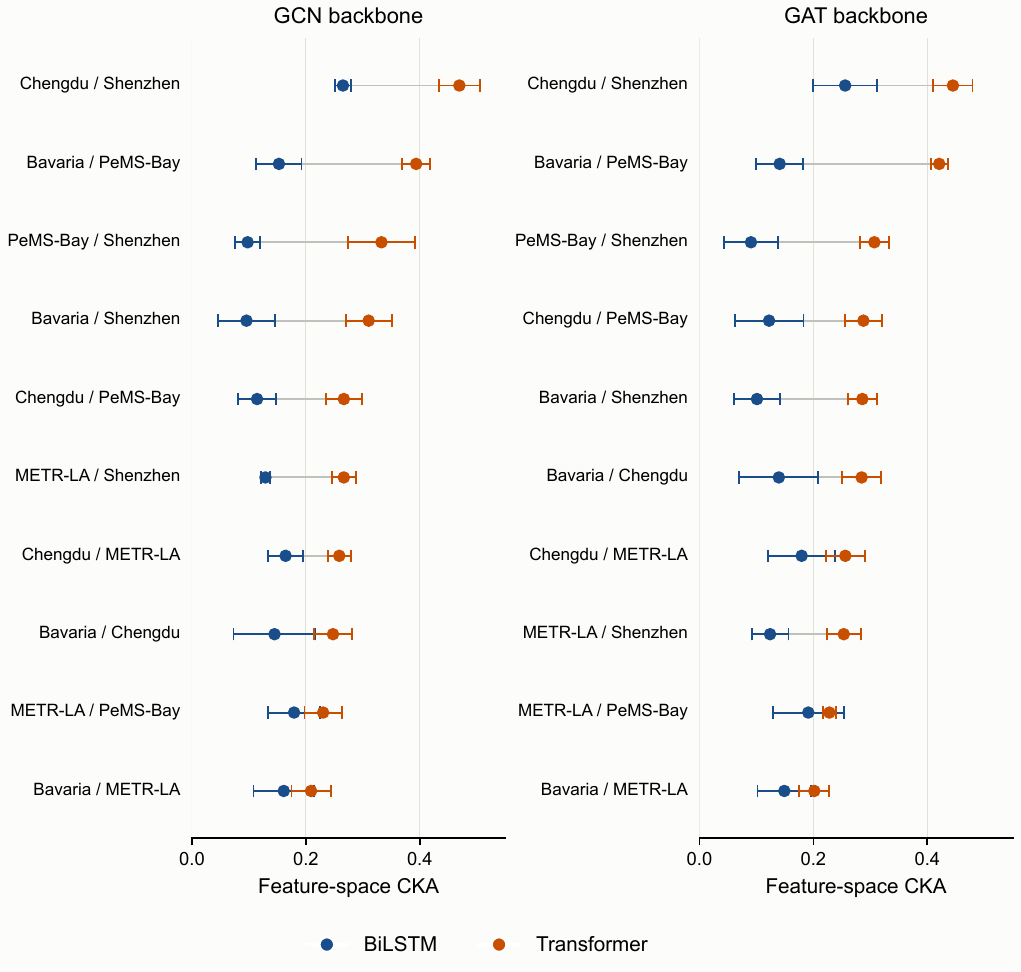}
  \caption{Cross-dataset feature-space CKA for every dataset pair under
    each of the four cells, in the shared-initialisation regime of
    \cref{sec:cka-cross}. Error bars are one standard deviation over the
    five initialisations. Under recurrent temporal modules, only the same-region urban pair is compatible; under attentional modules, the cross-region highway pair joins it in a separated top tier, and every other pair is lifted. Nine of the ten lifts are individually
    resolvable (\cref{tab:cross-cka}).}
  \label{fig:cross-dataset-error-bars}
\end{figure}

The preceding subsections concern models trained on one network. We now
ask whether models trained on different networks remain mutually
compatible, which bears directly on whether pre-trained STGNN weights can
be reused. Cross-dataset comparison requires the feature-space estimator
and the shared-initialisation restriction described in
\cref{sec:cka-cross}; the values below are comparable to one another but not interpretable as scale-free measures of dataset similarity.

\Cref{fig:cross-dataset-error-bars} shows the result, and the two temporal modules behave qualitatively differently. Under recurrent temporal modules, a single pair stands out: Chengdu and Shenzhen, the two same-region urban networks, at around 0.26, with every other pair falling below 0.19. The cross-region highway pair PeMS-Bay and Bavaria ranks 0.15, indistinguishable from pairs that share neither road type nor region. Among attentional temporal modules, Chengdu and Shenzhen remain the strongest pair at around 0.46, while PeMS-Bay and Bavaria rise to around 0.41 and join them in a clearly separated top tier. Every other pair is lifted as well.

To test whether these differences are robust to variation across initialisations, we ran a paired bootstrap over the five shared initialisations for each pair (\cref{tab:cross-cka}). A difference is considered resolved when its 95\% bootstrap confidence interval excludes zero. The attentional lift, meaning the increase in compatibility when the temporal module is changed from recurrent to attentional, is resolved on nine of the ten dataset pairs under both spatial backbones. The single exception is METR-LA and PeMS-Bay, which was already among the more compatible pairs under recurrent modules and has the least room to rise further. Within each attentional cell, the two top pairs are each individually resolved above all eight remaining pairs (\cref{tab:testB}), but the gap between them is not resolved: we cannot say whether Chengdu/Shenzhen or PeMS-Bay/Bavaria is the more compatible pair, only that both sit above the rest.

As a robustness check, we repeated the ranking with a basis-invariant measure that compares the sorted eigenvalue spectra of the feature covariance matrices rather than the covariances themselves. The check (\cref{app:basis-invariance}) confirms that both top pairs appear in the top four under both attentional cells, with rank agreement to feature-space CKA at $\rho=0.75$ and $\rho=0.93$. The two measures disagree about which pair leads.

Two same-type pairs are compatible, then, and no cross-type pair reaches
that level under any cell. But which of the two is compatible depends on
the temporal operator: the urban pair under both, the highway pair only
under attention. The temporal module choice does not merely scale how
similar two models look. It changes which networks a pre-trained model is
representationally compatible with, and it does so in a way that
specifically favours highway-to-highway reuse. The consequence for transfer is direct. A source-target compatibility ranking computed on a
recurrent baseline would miss a pair that is compatible under the
architecture actually deployed, so any CKA-based source screen has to be
computed on the deployment architecture rather than treated as a property
of the dataset pair.

\subsection{Cross-network compatibility is formed in Block~1}
\label{sec:transferable-structure}

\begin{figure}[t]
  \centering
  \includegraphics[width=\linewidth]{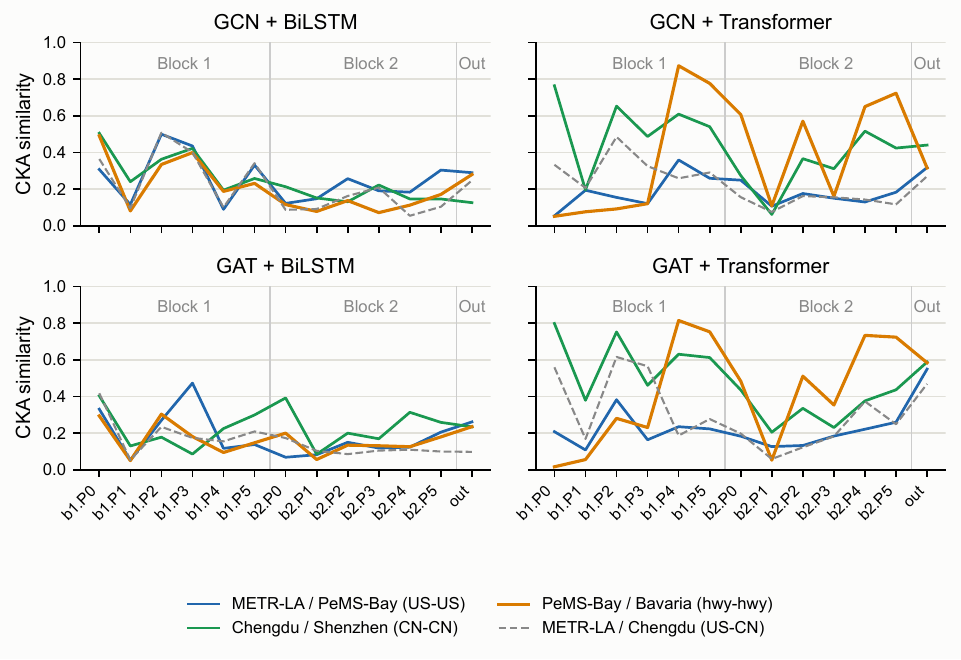}
  \caption{Cross-dataset CKA traced across all 13 probe positions for four representative dataset pairs, by cell. Compatibility for the highway pair is built through Block~1 under attentional temporal
    modules, starting near zero at the input projection and peaking at
    the Block~1 output; the same-region urban pair instead begins high
    and decays. Every pair loses ground at the Block~2 spatial sub-step
    and none recovers.}
  \label{fig:cross-dataset-profile}
\end{figure}

\Cref{fig:cross-dataset-profile} traces the same comparison across depth,
and shows that the two compatible pairs of \cref{sec:cross-dataset} reach
their compatibility by opposite routes.

Absolute CKA at the input projection is not a statement about anything
the model has learned; it reflects how similar the two datasets are
before any processing. The two measures diverge sharply here. Chengdu and
Shenzhen already share substantial similarity at the input projection,
around 0.72 under attentional cells, so for that pair, what matters is how
much survives. PeMS-Bay and Bavaria share almost nothing there, around
0.05, indistinguishable from an unrelated pair, so for that pair, what
matters is how much is created. A retention framing is informative only
for the first case, where the denominator is itself at the noise floor; it
is not, and we read the second pair in absolute terms.

Read that way, Block~1 does two different things. For the urban pair, it preserves input-level similarity imperfectly: 0.72 falls to
0.54 by the Block~1 output. For the highway pair under
attentional temporal modules it constructs compatibility from near
nothing, rising from 0.05 at the input projection to 0.79 at the Block~1
output, the highest value any pair reaches in either attentional cell.
The recurrent cells do not do this. Block~2 does neither: every pair
loses ground at its spatial sub-step, and none recovers by the output.

Compatibility across networks is therefore decided in Block~1, and the
mechanism differs by pair. This is the representational basis for a
freeze-Block-1, fine-tune-Block-2 prescription for attentional STGNNs
transferring between networks of the same road type. Block~1 holds, or
builds, the structure that generalises; Block~2 holds structure specific
to the training network and would have to be relearned on the target. We
present this as a prescription derived from representational evidence and
flag that it has not been validated against a full-retraining baseline.
Doing so is the natural next step and is left to future work.

\subsection{Within-model processing pipelines reveal dataset-specific structure under attention}
\label{sec:pipeline-similarity}

The cross-dataset comparisons reported so far ask whether two models,
trained on different networks, organise their latent features similarly at
matched depths. A different question is whether two models transform
information similarly from probe to probe as it passes through the
network. We call this the processing pipeline of a model, and it can be
read off the $13 \times 13$ within-model CKA matrix, whose $(i,j)$ entry
measures how similar the representations at probe $i$ and probe $j$ are
within a single trained model.

\begin{figure}[!ht]
  \centering
  \includegraphics{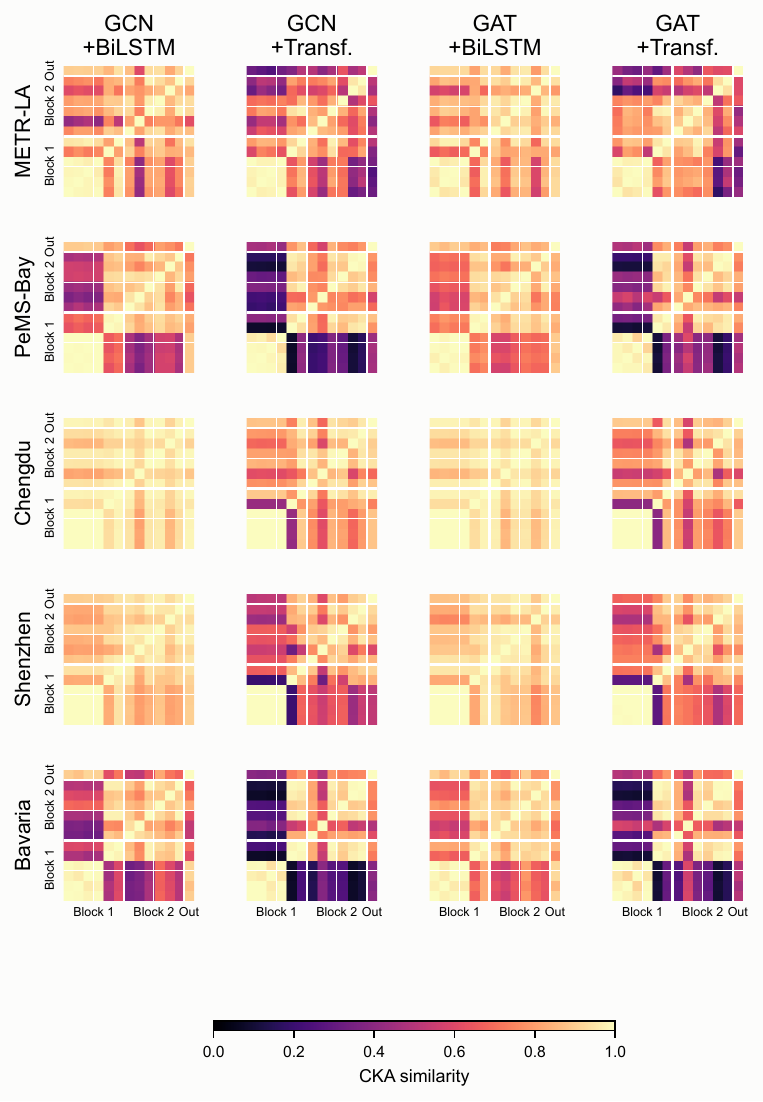}
  \caption{Within-model CKA between all pairs of the 13 probe positions,
    for each cell and dataset, at a single initialisation. Recurrent cells
    produce near-uniform matrices, indicating a representation that changes
    gradually through depth. Attentional cells produce strongly
    block-diagonal matrices, indicating that each block performs a distinct
    transformation. The PeMS-Bay and Bavaria panels resemble one another
    closely under every cell, as do the Chengdu and Shenzhen panels; the
    rank correlations quantifying this are given in
    \cref{tab:second-order}.}
  \label{fig:within-cka}
\end{figure}

\Cref{fig:within-cka} displays this matrix for each cell on each dataset.
Two patterns are immediately visible. First, the temporal module governs
the overall shape. Recurrent cells produce near-uniform matrices in which
most probe pairs are highly similar, indicating a representation that
changes gradually and evenly through depth. Attentional cells produce
block-diagonal matrices in which probes within the same block resemble one
another but resemble probes in the other block much less, indicating that
each block performs a distinct transformation.

Second, certain datasets produce strikingly similar matrices under every
cell. PeMS-Bay and Bavaria, the two highway networks in different regions,
show closely matching panel structures in all four cells. Chengdu and Shenzhen, the two urban networks, do the same. This is not the same
observation as cross-dataset feature-space CKA (\cref{sec:cross-dataset}): that measurement asks whether two models learn similar features, while
this one asks whether two datasets induce a similar processing trajectory
through the network. The two can come apart.

To move beyond visual comparison, we vectorise the upper triangle of each
$13 \times 13$ matrix and compute the Spearman rank correlation between
every pair of datasets, producing a $5 \times 5$ pipeline-similarity
matrix for each cell (\cref{tab:second-order}). Each entry in that table answers: how similarly do these two datasets' representations evolve from
layer to layer within this cell? PeMS-Bay and Bavaria are the most
pipeline-similar pair in all four cells, reaching $\rho = 0.94$ and
$0.95$ under the two attentional cells.

We now have two rankings for the same ten dataset pairs in each cell.
One comes from feature-space CKA (\cref{sec:cross-dataset}), measuring
whether the learned features themselves are similar. The other comes from
\cref{tab:second-order}, measuring whether the processing pipelines are
similar. Computing the Spearman correlation between these two ten-element vectors gives a single number per cell that summarises how well the two
rankings agree.

Under attentional temporal modules, they agree. The rank correlation
between the two rankings is $\rho = 0.78$ ($p = 0.008$) for the
message-passing spatial backbone and $\rho = 0.46$ ($p = 0.190$) for the
attentional spatial backbone. In the first case, the top two pairs are the
same two identified in \cref{sec:cross-dataset}, recovered by a wholly
independent measurement.

Under recurrent temporal modules, the agreement breaks down. The
corresponding rank correlations are $\rho = -0.41$ ($p = 0.240$) and
$\rho = -0.47$ ($p = 0.170$). Neither negative value is individually
significant at five datasets, but the sign is consistent across both
spatial backbones: pairs whose learned features end up most alike tend
not to be the pairs whose representations are built up most similarly.
This makes sense given the structure visible in \cref{fig:within-cka}.
Recurrent cells produce near-uniform within-model CKA matrices for every
dataset, so there is little dataset-specific structure for a
pipeline-similarity comparison to detect, and the resulting ranking is
weak and unstable.

Under an attentional temporal module, ``which datasets are compatible'' is
a coherent property: two structurally different measurements agree on the
answer. Under a recurrent temporal module, it is not. Feature-level and
pipeline-level compatibility become separate quantities that can pull in
different directions. This is a further consequence of the paper's central
finding. The attentional module does not merely raise cross-dataset
compatibility. It produces representations in which distinct ways of
asking ``are these two datasets similar'' converge on the same answer,
where the recurrent module produces representations in which they diverge.

\section{Discussion}
\label{sec:discussion}

\subsection{Reallocating STGNN design effort}

The central finding of this study is that the temporal module, not the
spatial operator, determines representational identity in the four-cell
factorial studied here. The two spatial operators produce representations
indistinguishable from initialisation noise on three of five networks and
only marginally above it on the other two, despite receiving at least as
much optimisation pressure as the temporal module. They converge because
the forecasting task, together with a fixed adjacency, constrains what the
spatial sub-step should compute closely enough that the aggregation
mechanism does not leave a representational signature.

Nothing here shows that a spatial operator outside the pair studied, for
instance one with an adaptive or learned adjacency, could not matter. What
it shows is that the two operators the field actually deploys, under
substantial optimisation pressure, arrive at indistinguishable
representations on fixed adjacencies of the sizes studied. That is a
statement about prevailing practice rather than about message passing
against attention in principle. It is nonetheless the statement a
practitioner needs, because prevailing practice is what they are choosing
between.

The practical implication is that design effort and parameter budget are
better spent on the temporal component. The attentional spatial operator
adds roughly 8,000 parameters and roughly 55\% more CPU inference time
over the message-passing one (\cref{app:cost}) and returns nothing
representationally. The temporal swap adds roughly 17,000 parameters and
roughly 26\% more time but produces a representational change several
times the noise floor. The cheaper spatial operator is the rational
default unless there is specific evidence, on a specific graph, that the
attentional one adds value. We note that latency and arithmetic
disagree about which swap is expensive (\cref{app:cost-figure}), so this
recommendation is about current implementations rather than about the
operators in principle.

\subsection{Implications for cross-network reuse}

The cross-dataset analysis has a direct consequence for practitioners
considering pre-training. A source-selection procedure that evaluates
candidate sources on one architecture and deploys on another risks
discarding compatible pairs or selecting incompatible ones, because the
compatibility ranking changes with the temporal module. PeMS-Bay and
Bavaria are indistinguishable from unrelated pairs under a recurrent
temporal module but are among the two most compatible under an attentional
one. A practitioner evaluating sources with a recurrent model and
deploying an attentional one would miss this pair entirely.

The layer-level finding constrains where fine-tuning effort should go.
Under attentional temporal modules, Block~1 holds or constructs the
structure that generalises across same-type networks, while Block~2 holds
structure specific to the training network. This suggests freezing the
first block and re-training the second on the target as a starting
protocol. We have not validated this against a full retraining baseline
and flag it as a hypothesis derived from representational evidence rather
than a demonstrated procedure. Validation using an existing
pre-train/fine-tune infrastructure is the natural next step.

Three independent measurements converge on the same pair of networks, supporting this reading. PeMS-Bay and Bavaria are the second most compatible
pair by feature-space CKA under attentional temporal modules
(\cref{sec:cross-dataset}), the pair whose cross-network compatibility is
most sharply constructed within Block~1
(\cref{sec:transferable-structure}), and the most pipeline-similar pair in
all four cells (\cref{sec:pipeline-similarity}). These are different
quantities computed by different procedures, and their agreement is not
guaranteed by construction. Those two highway networks are on different
continents, with different sensor densities and administered by different authorities, should converge in this way is the clearest evidence in this study that road type organises what these models learn more strongly than geography does. We note, however, that the third highway network, METR-LA, does not join them on any of the three measurements, so the finding is about a specific pair rather than about highway networks as a
class.

\subsection{What representational measurements can and cannot say}

The measurements reported here are geometric. They say whether two
representations are similar in shape, whether that similarity is built up
or lost through depth, and whether it tracks with identifiable properties
of the data such as road type. They do not say what specific traffic domain
knowledge the layers encode. Whether Block~1 learns road-type identity,
free-flow speed distributions, signal-timing patterns, or some other structural property of the network is a question for behavioural probing,
in which lightweight classifiers are trained on frozen activations to test
for specific features, rather than for the geometric measurements used
here. This is a natural direction for follow-up work and would convert the
freeze/fine-tune prescription from a layer-level claim into a
feature-level one.

Two further boundaries are worth stating. The oversmoothing result shows
that Dirichlet energy rises from Block~1 to Block~2 in every cell on every
network, so depth two is not oversmoothing-limited. It does not show that
a depth of two is optimal. A depth sweep would be needed for that, and the
energy trajectory at greater depths could look very different. The
pipeline-similarity result shows that under recurrent temporal modules, the
two notions of dataset compatibility diverge, which limits the reliability
of any single similarity measure as a source-selection screen in that
regime. Under attentional modules, the two agree, but the agreement rests
on five datasets and ten pairs, and the negative rank correlations under
recurrence, while consistent in sign across spatial backbones, are not
individually significant. More datasets would tighten this.

\subsection{Limitations and future work}
\label{sec:limitations}
Three features of the design bound what this study can claim, and each point to a specific extension. The first concerns the operators themselves. The factorial isolates the two
spatial and two temporal operators the field most commonly deploys, and establishes that within this pair, the spatial choice carries no representational signature while the temporal choice determines identity. This is the comparison a practitioner faces, and settling it cleanly required holding the level count at two, so that each slot contrasts exactly one pair of inductive biases. The same protocol extends directly to further levels: adaptive or learned adjacency and diffusion convolution in the spatial slot, dilated or gated temporal convolution in the temporal one. Whether the spatial null survives an operator that learns its own adjacency, and so is not constrained by a fixed graph in the way we argue
drives convergence, is the most informative next level to add.

The second concerns the template into which those operators are placed. Fixing a single minimal macro-template across all four cells is what makes
any observed representational difference attributable to the swapped slot, and the accuracy cost of that choice is quantified rather than hidden
(\cref{sec:accuracy}). The natural extension is to reintroduce the frontier machinery, adaptive adjacency, gated multi-scale temporal convolution and
cross-block skip connections, uniformly across all four cells rather than selectively, which preserves the attribution while raising the accuracy baseline. That would test whether the temporal asymmetry reported here is a property of the message-passing-and-recurrence skeleton itself or only of its minimal form, and it is the cleanest way to connect these measurements to models in current deployment.

The third concerns the amount of data behind each comparison. Five datasets across three regions and two road types make central attribution possible, since the conventional four-dataset benchmark treats region and road type together and cannot support it; five initialisations per cell turn a raw CKA value into a calibrated one. Together, they resolve the primary claims on every network. Secondary comparisons sit closer to the resolution limit: the ordering within the top cross-dataset cluster, the spatial contrast on two of five networks, and the sign of the pipeline-similarity correlation under recurrent modules. These are the
comparisons that additional networks, in particular, further European or non-Chinese urban ones, would sharpen, and they bear on refinements to the
findings rather than on the findings themselves.

\section{Conclusion}
\label{sec:conclusion}

This paper asked a question about a widely used family of traffic-forecasting models: when engineers devote effort to improving the part of the model that handles road geometry rather than the part that handles time, is that effort well spent? Across 100 trained models, five road networks on three continents, and four architectural variants with similar forecasting accuracy, the answer is no. Changing how a model processes time changes what it has actually learned several times more than changing how it processes the road network, even though both parts of the model are trained equally hard. Swapping the road-network component, by contrast, barely moves the needle: two different ways of processing the same road graph tend to settle into near-identical internal representations.

This matters because forecasting accuracy alone would never have revealed it. The gap between the lowest and highest MAE averaged about 1\% across datasets and forecast horizons. It is only by opening the models and measuring what they represent internally that the real difference becomes apparent. We also show that a popular explanation for why these models are kept shallow, namely the fear that stacking more layers blurs together the information at each location, does not hold up: representations become more, not less, distinct with depth in every model we tested.

The same design choice also governs cross-network compatibility: whether a model trained on one city or country transfers meaningfully to another. Disentangling region from road type, made possible here by the addition of a German highway network alongside the standard US-highway and China-urban benchmarks, shows that road type is the stronger organising factor: two highway networks on different continents converge to compatible representations, while two networks sharing a country but differing in road type do not. This compatibility, however, is not a property of the datasets alone. It emerges under one temporal architecture and is largely absent under the other, meaning a compatibility screen is architecture-conditional rather than portable. In practice, transfer learning changes what a source-selection step should measure: not which datasets look alike in the abstract, but which look alike under the specific model being deployed.

Beyond the headline finding, the paper contributes a measurement protocol as much as a result. The noise-floor-calibrated CKA comparison, the separation of paired within-dataset and unpaired cross-dataset estimators, and the accompanying gradient, Dirichlet energy, and cost accounting together provide a template for asking the same question: which architectural component actually shapes what a model has learned, in other spatiotemporal or multi-branch settings beyond traffic. In practice, the results imply a reallocation of engineering effort: under the regime tested, the temporal module is both the cheaper component to upgrade and the one that carries the greater representational and transfer consequences, while spatial-operator choice can largely be made on cost grounds alone. More broadly, the study is a caution against reading architectural importance from benchmark accuracy: two models can achieve similar MAE while differing substantially in what they have learned internally, and that difference is only visible to a measurement designed to detect it.

\section*{Acknowledgements}
This work was supported by the International Graduate School of Science and Engineering (IGSSE) of the Technical University of Munich (TUM) through the MINDMAP project and by the European Union’s Horizon Europe research and innovation programme under the project \textit{Safe and Comprehensive Urban Development and Transport Management for Disruption-Resilient Operations (SCUDO)} [Grant Agreement No. 101203037]

\section*{Declaration of generative AI and AI-assisted technologies in the manuscript preparation}
During the preparation of this work, the author(s) used Claude, developed by Anthropic, for paraphrasing, summarising, and grammar checking. After using this tool/service, the author(s) reviewed and edited the content as needed and take(s) full responsibility for the content of the published article.

\bibliographystyle{cas-model2-names}

\bibliography{references}

\newpage

\begin{appendices}

\section{Factorial Contrast Details}
\label{app:contrasts}

\subsection{Bootstrap intervals for the factorial contrasts}
\label{app:st-bootstrap}

\Cref{tab:st-bootstrap} reports the bootstrap mean and 95\% interval for
the spatial and temporal contrasts and for each contrast's ratio to its
own matched noise floor, per dataset. Each ratio interval is obtained by
resampling the numerator and denominator independently over 10,000 iterations.

The temporal ratio excludes 1 on every network. The spatial ratio excludes
1 on three of five (METR-LA, PeMS-Bay, Bavaria) and includes it on
Chengdu and Shenzhen. The comparative claim of \cref{sec:temporal-dominates},
that the temporal contrast exceeds the spatial one by a factor of roughly
three to five, does not depend on whether the spatial contrast clears its
own floor.

\section{Cross-Dataset Analysis Details}
\label{app:cross-dataset}

\subsection{Compatibility lift under both spatial backbones}
\label{app:testA}

\Cref{tab:cross-cka} reports a paired bootstrap of the mean compatibility
lift from a recurrent to an attentional temporal module, across the five
shared initialisations per pair, for both spatial backbones.

The same nine of ten pairs resolve under both backbones, and the same
pair fails to resolve under either. This backbone invariance is a further
instance of the paper's central finding: swapping the spatial operator
leaves the cross-dataset structure essentially unchanged.

\subsection{Pair ordering within attentional cells}
\label{app:testB}

\Cref{tab:testB} ranks all ten dataset pairs by mean
shared-initialisation feature-space CKA within each attentional cell.

Chengdu/Shenzhen and PeMS-Bay/Bavaria are each resolved above all eight
lower-ranked pairs on an unpaired bootstrap (10,000 resamples). Their
mutual gap is not resolved in either cell. The remaining eight form a
partial order: each is resolved above most, but not all pairs ranked below
it.

\subsection{Second-order pipeline similarity}
\label{app:second-order}

\Cref{tab:second-order} reports the Spearman rank correlation between the
vectorised upper triangles of within-model CKA matrices
(\cref{fig:within-cka}), for each dataset pair and each cell. This
measures how similarly two datasets' representations transform from probe
to probe, which is the quantity discussed in
\cref{sec:pipeline-similarity}.

\section{Computational Cost Details}
\label{app:cost}

\subsection{Cost table and measurement protocol}

\Cref{tab:cost} reports parameters, forward-pass arithmetic, and
wall-clock inference latency for each cell on each dataset.

\textbf{Parameters.} All five datasets supply a single speed channel, so the input projection contributes the same number of parameters in every
case. Differences between cells arise from slot design: the attentional temporal operator adds approximately 17,000 parameters over the recurrent
one, and the attentional spatial operator approximately 8,000 over the
message-passing one.

\textbf{Arithmetic.} Floating-point operations are counted analytically
as multiply-accumulate pairs for a single input sample and reported in
GFLOPs. The per-operator expressions are given below.
Writing $|\mathcal{E}'| = |\mathcal{E}| + N$ for the edge count after
self-loop insertion and $d_\mathrm{ff}$ for the feed-forward width of the
Transformer encoder layer:
\begin{align*}
  \text{input projection:}\;& T N d \\
  \text{message-passing spatial:}\;&
    T\!\left(N d^2 + |\mathcal{E}'| d\right) \\
  \text{attentional spatial:}\;&
    T\!\left(2 N d^2 + 2 |\mathcal{E}'| d\right) \\
  \text{recurrent temporal:}\;&
    2 N T \cdot 4 h (d + h), \quad h = d/2 \\
  \text{attentional temporal:}\;&
    N\!\left[4 T d^2 + 2 T^2 d + 2 T d\, d_\mathrm{ff}\right] \\
  \text{output head:}\;& N d H
\end{align*}
Spatial cost scales with $|\mathcal{E}|$ because the template reshapes to
$\mathbb{R}^{B' \times N \times d}$ before each graph convolution; temporal cost does not.

\textbf{Latency.} Inference time is measured on AMD Ryzen 7 7840HS with
batch size $B = 32$, over 100 timed forward passes following 10 warm-up
passes, models in evaluation mode with gradients disabled. The reported
statistic is the mean and standard deviation in milliseconds per sample.
CPU rather than GPU latency is reported because data-transfer overhead
dominates GPU runtime at this model size.

\begin{table}[h]
\centering
\footnotesize
\setlength{\tabcolsep}{4pt}
\caption{Bootstrap intervals (10,000 resamples) for the spatial ($S$)
and temporal ($T$) contrasts and their ratios to matched noise floors.
Contrast means are in units of $1 - \mathrm{CKA}$. A ratio interval
excluding 1 indicates a contrast resolvable above its floor.}
\label{tab:st-bootstrap}
\begin{tabular}{@{}lrrrr@{}}
\toprule
Dataset & $S$ (mean [CI]) & $S$/floor & $T$ (mean [CI]) & $T$/floor \\
\midrule
METR-LA  & 0.072 [0.067, 0.077] & 1.53$\times$ [1.34, 1.76]
         & 0.276 [0.269, 0.283] & 3.40$\times$ [2.84, 4.08] \\
PeMS-Bay & 0.113 [0.103, 0.123] & 1.34$\times$ [1.15, 1.57]
         & 0.367 [0.342, 0.393] & 5.53$\times$ [4.45, 6.94] \\
Chengdu  & 0.044 [0.037, 0.052] & 0.97$\times$ [0.76, 1.24]
         & 0.229 [0.219, 0.239] & 4.55$\times$ [3.72, 5.75] \\
Shenzhen & 0.060 [0.052, 0.068] & 1.20$\times$ [0.97, 1.51]
         & 0.291 [0.278, 0.304] & 4.62$\times$ [4.15, 5.20] \\
Bavaria  & 0.077 [0.072, 0.083] & 1.21$\times$ [1.07, 1.37]
         & 0.335 [0.319, 0.352] & 8.03$\times$ [6.64, 9.98] \\
\bottomrule
\end{tabular}
\end{table}

\begin{table}[h]
\centering
\footnotesize
\setlength{\tabcolsep}{4pt}
\caption{Paired bootstrap (10,000 resamples) of the mean
recurrent-to-attentional compatibility lift $\Delta$, sorted by
the message-passing value. The bolded row is the only pair not
resolved under either backbone.}
\label{tab:cross-cka}
\begin{tabular}{@{}lcc@{}}
\toprule
Pair & GCN backbone, $\Delta$ [95\% CI] & GAT backbone, $\Delta$ [95\% CI] \\
\midrule
Bavaria / PeMS-Bay    & $+0.241$ [$+0.197$, $+0.284$] & $+0.280$ [$+0.260$, $+0.303$] \\
PeMS-Bay / Shenzhen   & $+0.235$ [$+0.178$, $+0.292$] & $+0.217$ [$+0.188$, $+0.239$] \\
Bavaria / Shenzhen    & $+0.214$ [$+0.151$, $+0.257$] & $+0.185$ [$+0.134$, $+0.229$] \\
Chengdu / Shenzhen    & $+0.204$ [$+0.181$, $+0.233$] & $+0.189$ [$+0.134$, $+0.239$] \\
Chengdu / PeMS-Bay    & $+0.152$ [$+0.125$, $+0.182$] & $+0.166$ [$+0.131$, $+0.202$] \\
METR-LA / Shenzhen    & $+0.138$ [$+0.117$, $+0.157$] & $+0.129$ [$+0.094$, $+0.158$] \\
Bavaria / Chengdu     & $+0.103$ [$+0.048$, $+0.142$] & $+0.145$ [$+0.061$, $+0.209$] \\
Chengdu / METR-LA     & $+0.094$ [$+0.054$, $+0.121$] & $+0.077$ [$+0.017$, $+0.136$] \\
\textbf{METR-LA / PeMS-Bay} & \textbf{$+0.051$ [$-0.008$, $+0.104$]}
                          & \textbf{$+0.037$ [$-0.006$, $+0.086$]} \\
Bavaria / METR-LA     & $+0.048$ [$+0.012$, $+0.094$] & $+0.053$ [$+0.000$, $+0.108$] \\
\bottomrule
\end{tabular}
\end{table}

\begin{table}[h]
\centering
\footnotesize
\setlength{\tabcolsep}{5pt}
\caption{Dataset pairs ranked by mean shared-initialisation feature-space
CKA ($n = 5$) within each attentional cell.}
\label{tab:testB}
\begin{tabular}{@{}llrr@{}}
\toprule
Rank & Pair & GCN+Trf & GAT+Trf \\
\midrule
1  & Chengdu / Shenzhen                   & 0.470 $\pm$ 0.036 & 0.445 $\pm$ 0.034 \\
2  & PeMS-Bay / Bavaria                   & 0.394 $\pm$ 0.025 & 0.421 $\pm$ 0.015 \\
3  & PeMS-Bay / Shenzhen                  & 0.333 $\pm$ 0.059 & 0.307 $\pm$ 0.025 \\
4  & Shenzhen / Bavaria                   & 0.310 $\pm$ 0.040 & 0.286 $\pm$ 0.026 \\
5  & METR-LA / Shenzhen                   & 0.267 $\pm$ 0.021 & 0.253 $\pm$ 0.030 \\
6  & METR-LA / Chengdu                    & 0.259 $\pm$ 0.020 & 0.256 $\pm$ 0.035 \\
7  & Chengdu / Bavaria                    & 0.247 $\pm$ 0.033 & 0.285 $\pm$ 0.034 \\
8  & METR-LA / PeMS-Bay                   & 0.230 $\pm$ 0.033 & 0.228 $\pm$ 0.012 \\
9  & METR-LA / Bavaria                    & 0.209 $\pm$ 0.034 & 0.203 $\pm$ 0.026 \\
\bottomrule
\end{tabular}
\end{table}

\begin{table}[h]
\centering
\footnotesize
\setlength{\tabcolsep}{3pt}
\caption{Second-order pipeline similarity: Spearman $\rho$ between
vectorised within-model CKA upper triangles, per cell.
M = METR-LA, P = PeMS-Bay, C = Chengdu, S = Shenzhen, B = Bavaria.}
\label{tab:second-order}
\begin{tabular}{@{}l cccc c cccc@{}}
\toprule
\multicolumn{5}{c}{GCN+BiLSTM} & \multicolumn{5}{c}{GCN+Transformer} \\
 & M & P & C & S & B & M & P & C & S \\
\cmidrule(lr){1-5}\cmidrule(lr){6-10}
P & .70 & & & & & .50 & & & \\
C & .79 & .47 & & & & .47 & .74 & & \\
S & .84 & .79 & .74 & & & .51 & .70 & .91 & \\
B & .63 & .89 & .41 & .69 & & .43 & .94 & .65 & .65 \\
\bottomrule
\end{tabular}
\vspace{4pt}
\begin{tabular}{@{}l cccc c cccc@{}}
\toprule
\multicolumn{5}{c}{GAT+BiLSTM} & \multicolumn{5}{c}{GAT+Transformer} \\
 & M & P & C & S & B & M & P & C & S \\
\cmidrule(lr){1-5}\cmidrule(lr){6-10}
P & .57 & & & & & .56 & & & \\
C & .80 & .59 & & & & .34 & .48 & & \\
S & .88 & .64 & .79 & & & .59 & .84 & .63 & \\
B & .46 & .86 & .56 & .49 & & .47 & .95 & .51 & .82 \\
\bottomrule
\end{tabular}
\end{table}

\begin{table}[t]
\centering
\footnotesize
\setlength{\tabcolsep}{5pt}
\renewcommand{\arraystretch}{1.1}
\caption{Computational cost of the four model cells. Parameters are architecture-wide (identical across datasets). GFLOPs computed analytically per forward pass (one sample). CPU latency: mean\,$\pm$\,std over 100 timed runs (10 warm-up) with batch size~32, measured on an AMD Ryzen~7 7840HS using \texttt{time.perf\_counter}. All models run in inference mode (no gradients).}
\label{tab:cost}
\begin{tabular}{@{}llrrrr@{}}
\toprule
Model & Dataset & $N$ & Params & GFLOPs & CPU (ms/sample) \\
\midrule
  \multirow{5}{*}{GCN + BiLSTM} 
   & METR-LA   & 207 & \multirow{5}{*}{60,044} & 0.29 & $7.25 \pm 0.26$  \\
   & PeMS-Bay  & 325 &                         & 0.46 & $11.25 \pm 0.32$ \\
   & Chengdu   & 524 &                         & 0.73 & $10.22 \pm 0.33$ \\
   & Shenzhen  & 627 &                         & 0.88 & $20.86 \pm 0.99$ \\
   & Bavaria   & 178 &                         & 0.25 & $3.43 \pm 0.21$  \\
\cmidrule(l{2pt}r{2pt}){1-6}
  \multirow{5}{*}{GCN + Transformer} 
   & METR-LA   & 207 & \multirow{5}{*}{76,812} & 0.39 & $9.05 \pm 0.77$  \\
   & PeMS-Bay  & 325 &                         & 0.61 & $14.41 \pm 0.43$ \\
   & Chengdu   & 524 &                         & 0.97 & $15.15 \pm 0.30$ \\
   & Shenzhen  & 627 &                         & 1.17 & $26.38 \pm 0.62$ \\
   & Bavaria   & 178 &                         & 0.33 & $4.74 \pm 0.14$  \\
\cmidrule(l{2pt}r{2pt}){1-6}
  \multirow{5}{*}{GAT + BiLSTM} 
   & METR-LA   & 207 & \multirow{5}{*}{68,620} & 0.34 & $13.32 \pm 0.56$ \\
   & PeMS-Bay  & 325 &                         & 0.53 & $19.92 \pm 0.55$ \\
   & Chengdu   & 524 &                         & 0.84 & $14.56 \pm 0.75$ \\
   & Shenzhen  & 627 &                         & 1.02 & $35.79 \pm 1.03$ \\
   & Bavaria   & 178 &                         & 0.28 & $5.00 \pm 0.11$  \\
\cmidrule(l{2pt}r{2pt}){1-6}
  \multirow{5}{*}{GAT + Transformer} 
   & METR-LA   & 207 & \multirow{5}{*}{85,388} & 0.43 & $15.23 \pm 0.54$ \\
   & PeMS-Bay  & 325 &                         & 0.68 & $23.28 \pm 1.08$ \\
   & Chengdu   & 524 &                         & 1.08 & $19.40 \pm 0.86$ \\
   & Shenzhen  & 627 &                         & 1.31 & $36.78 \pm 1.23$ \\
   & Bavaria   & 178 &                         & 0.37 & $6.45 \pm 0.13$  \\
\bottomrule
\end{tabular}
\end{table}

\subsection{Cost versus representational effect}
\label{app:cost-figure}

\begin{figure}[h]
  \centering
  \includegraphics[width=\linewidth]{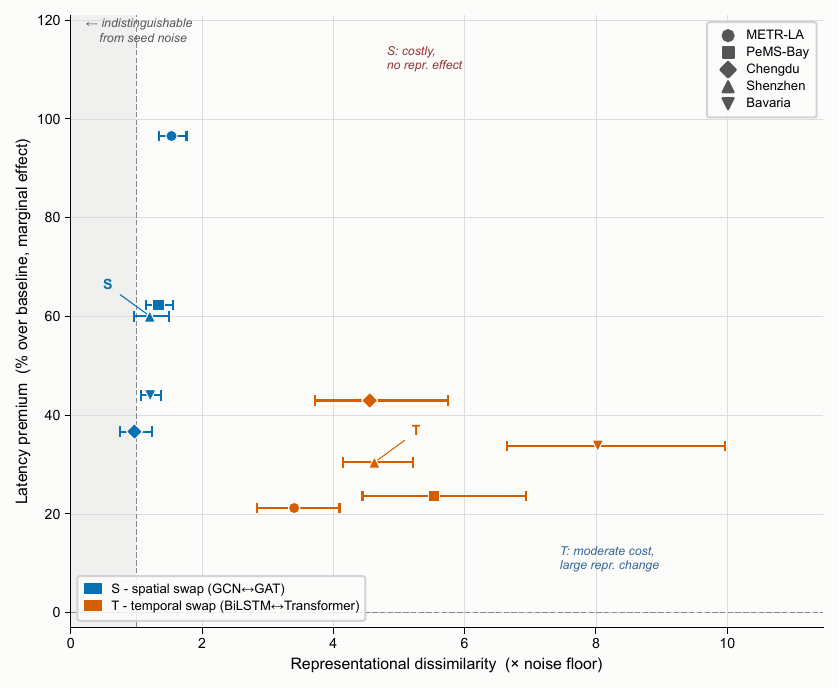}
  \caption{Marginal inference-latency premium against representational
    dissimilarity in units of the matched noise floor, for the spatial
    and temporal contrasts. Both-slot contrasts are omitted because
    neither level is uniformly cheaper.}
  \label{fig:cost}
\end{figure}

\Cref{fig:cost} plots the marginal inference-latency premium of each
contrast against its representational effect. The two contrasts fall in opposing quadrants on
every dataset: the spatial swap is costly without representational
return, the temporal swap is cheaper with a large one.

Latency and arithmetic disagree about which swap is expensive: counted as
FLOPs the spatial swap costs about 14\% and the temporal about 31\%,
reversing the ordering (\cref{tab:cost}). The reversal reflects current
kernel maturity rather than the operators themselves.

\section{Numerical and Methodological Checks}
\label{app:checks}

\subsection{Basis-invariance robustness check}
\label{app:basis-invariance}

Feature-space CKA (\cref{sec:cka-cross}) is not invariant to the rotation
of the feature basis introduced at initialisation. To confirm that the
cross-dataset pair ordering reported in \cref{sec:cross-dataset} is not
an artefact of the shared-initialisation regime, we compute a
basis-invariant similarity measure on the same activations.

For each model at each probe, we compute the centred feature covariance
$\mathbf{G} = (\bX - \bar{\bX})^\top(\bX - \bar{\bX})/(n-1) \in
\mathbb{R}^{d \times d}$ and its eigenvalue spectrum
$\boldsymbol{\lambda} \in \mathbb{R}^d$, sorted in descending order.
The sorted spectrum is invariant to orthogonal transformation. Between the two models, we report the Pearson correlation of the sorted spectra as
the basis-invariant similarity measure. Spearman correlation of sorted
spectra are degenerate, since both vectors have identical ranks by
construction, and is not used.

At each same-initialisation pair, the per-probe Pearson values are averaged
to one scalar; mean and standard deviation across the five initialisations give the reported values. The rank-order correlation between the ten
cross-dataset pair values under this measure and under feature-space CKA
is reported per cell in \cref{sec:pipeline-similarity}.

\textbf{Results.} Under attentional cells, the rank agreement with
feature-space CKA is strong: $\rho = 0.75$ ($p = 0.013$) for
GCN+Transformer and $\rho = 0.93$ ($p < 0.001$) for GAT+Transformer.
Both top pairs (Chengdu/Shenzhen and PeMS-Bay/Bavaria) appear in the top
four under both measures; their mutual ordering within the top cluster is
not consistent between the two, so we do not claim one. Under recurrent
cells the measure is not discriminative: $\rho = 0.14$ ($p = 0.70$) for
GCN+BiLSTM and $\rho = 0.55$ ($p = 0.098$) for GAT+BiLSTM.

\textbf{Caveat.} The pooled activations have a low effective rank
($\mathrm{sum}(\lambda)/\max(\lambda) \in [1.5, 2.3]$ across all cells
and datasets), reflecting the mean-node pooling of \cref{sec:cka}. This
limits the spectrum's ability to discriminate between pairs, and measured Pearson values are uniformly high (0.95--0.99). The measure is used here
as a rank-order check on feature-space CKA and not as a standalone
similarity measure.

\section{Training Protocol}
\label{app:training}

All four cells and all five datasets were trained using identical hyperparameters. 
Models were optimised using Adam with a constant learning rate of $10^{-3}$ (no 
learning rate scheduler) and a weight decay of $10^{-4}$. We trained for up to 
$100$ epochs with a batch size of $B = 32$, applying early stopping with a 
patience of $20$ epochs monitored on validation Mean Absolute Error. 
Training was supervised using a masked MAE loss that excludes 
zero-valued targets, and gradients were clipped to a maximum norm of $5.0$ to 
ensure stability.

\end{appendices}

\end{document}